\documentclass[11pt]{article}
\usepackage{acl} %
\usepackage{times}
\usepackage{latexsym}
\usepackage[T1]{fontenc}
\usepackage[utf8]{inputenc}
\usepackage{microtype}
\usepackage{inconsolata}
\usepackage{graphicx}
\usepackage{booktabs}
\usepackage{amsmath}
\usepackage{tabularx}
\usepackage{listings}
\usepackage{xcolor}\usepackage{colortbl}
\usepackage[normalem]{ulem}
\newcommand{\proginf}{\textsc{ProgInf}}
\newcommand{\plaideval}{PLAIDEval}
\usepackage{todonotes}
\usepackage{enumitem}
\usepackage{placeins} %

\newcommand{\mprog}{\textsc{m-program}}
\newcommand{\minstruct}{\texttt{m.instruct()}}

\title{Programmatic Inference: Compiling Language-Model Requests into Self-Verifying Programs}

\author{
Shanmukha Guttula \quad Yi Zhou \quad Rohan Kulkarni \quad Sadhana Kumaravel \\
\textbf{Siva Sankalp Patel \quad Kshitij Fadnis \quad Sara Rosenthal \quad Sungeun An} \\
\textbf{Chad DeLuca \quad Hima Patel \quad Danish Contractor} \\[2pt]
IBM Research AI \\[2pt]
 \small\texttt{\{yi.zhou, rohan-kulkarni7, sadhana.kumaravel1, siva.sankalp.patel, sungeun.an, danish.contractor\}@ibm.com} \\
 \small\texttt{\{shagutt1, himapatel\}@in.ibm.com}, \ \texttt{\{kpfadnis, sjrosenthal, delucac\}@us.ibm.com}
}

\lstdefinestyle{prompt}{basicstyle=\ttfamily\scriptsize,breaklines=true,breakatwhitespace=false,columns=fullflexible,keepspaces=true,frame=single,framerule=0.3pt,rulecolor=\color{gray},xleftmargin=2pt,xrightmargin=2pt,upquote=true,literate={—}{{---}}1}
\begin{document}
\maketitle

\begin{abstract}
Conventional language-model inference treats each request as a
single answer-generation task, making it difficult to verify
individual requirements, localize failures, or repair only the
part that failed. We introduce \emph{Programmatic Inference} (\proginf{}), an
inference paradigm in which a model compiles a bounded
natural-language request into an executable, request-specific
program. The model synthesizes the complete program, including
any decomposition, dependencies, control flow, instruction-derived
verifiers, and local repair policy. Each program is scoped to
one request, performs deterministic operations in Python, and
delegates semantic operations to language-model calls.
We train program generators from Granite-4.1-3B and
Granite-4.1-8B through supervised fine-tuning followed by GRPO,
rewarding answer quality and program construction. The corresponding
frozen base model answers the program's model calls. Across seven
instruction-following benchmarks and three capability probes,
Programmatic Inference improves over direct generation by 4.7 and
5.3 points on the instruction-following macro, and by 4.4 and 5.0
points overall, for 3B and 8B respectively.
On fixed programs, local repair adds gains with fewer generated
tokens than rejection sampling or Best-of-$N$. Executing the same
3B-generated programs with an 8B executor provides further gains
without retraining the generator. Demo: \url{https://huggingface.co/spaces/ibm-granite/programmatic-inference}
\end{abstract}

    \section{Introduction}
    
Considerable research has focused on transforming large language models (LLMs) into capable agents through external harnesses that enable tool use~\citep{schick2023toolformer,yao2023react}, long-horizon execution~\citep{yang2024sweagent}, and experiential learning~\citep{shinn2023reflexion,zhao2024expel}. In parallel, advances in model architectures~\citep{dao2022flashattention}, serving systems~\citep{kwon2023vllm,zheng2024sglang}, and scalable inference~\citep{leviathan2023speculative} have made model endpoints increasingly efficient. Yet conventional inference calls remain unreliable in familiar ways: given a request containing several requirements, a model may silently omit some~\citep{zhou2023ifeval,jiang2024followbench,harada2025manyifeval}, produce plausible but incorrect intermediate results~\citep{lightman2024verify}, and provide little evidence that individual requirements were met. These failures can occur for requirements that admit executable checks---valid JSON, exactly three items, or a total that agrees with a table. Models can critique and revise intermediate results within a chain of thought~\citep{wei2022cot,madaan2023selfrefine}, but such checks are themselves token predictions: they need not be executable, their outcomes do not necessarily govern explicit control flow, and failures cannot reliably be isolated to individual substeps~\citep{huang2024selfcorrect,turpin2023unfaithful}.  Further, generation is
  stochastic, the same checkable requirement can pass on one sample and fail on the next~\citep{atil2025nondeterminism}. Thus, when one component of the response is defective, standard retry
  strategies typically regenerate the complete response rather than selectively repairing the failed computation~\citep{cobbe2021verifiers,wang2023selfconsistency}.

  To overcome such weaknesses, systems often employ application-specific scaffolding including prompt decomposition~\citep{khot2023decomp}, validation rules~\citep{beurerkellner2023prompting}, retry loops~\citep{chen2024selfdebug}, and more complex agent harnesses~\citep{wu2023autogen,anthropic2024agents}. While such machinery can substantially improve reliability, it remains {\em external} to the inference abstraction and is typically redesigned for each prompt or agent node in an application~\citep{khattab2023dspy,zaharia2024compound}. %
\begin{figure*}[ht]
\centering
\includegraphics[width=\textwidth]{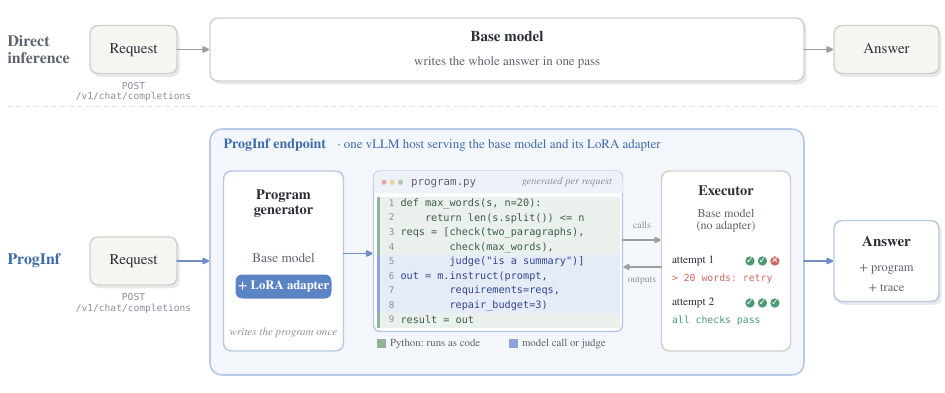}
\caption{Direct inference and \proginf{}, both requested through a
\texttt{/v1/chat/completions} route. In direct inference the base model writes
the whole answer in one pass. In \proginf{} one vLLM host serves the base model
and its LoRA adapter: the program generator (base model with the adapter) writes
a request-specific program, in which Python does exact work such as counting
words and an \texttt{m.instruct()} sends each language step, with its checks, to the
executor (the same base model without the adapter). When a check fails, only
that call is retried, with the reason (attempt~1 to attempt~2). The response
carries the answer and the program along with the per-call trace (Section~\ref{sec:endpoint}).}
\label{fig:overview}
\end{figure*}

  We introduce \emph{Programmatic Inference} (\proginf{}), an inference paradigm in which a model compiles a natural-language request into an executable, request-specific program and executes it (Figure~\ref{fig:overview}). This formulation has several advantages. First, the generated program represents the request's decomposition, dependencies, and control flow, expressing deterministic computation in Python and delegating semantic computation to language-model calls. Second, it can contain instruction-derived verifiers and repair logic that re-executes failed \emph{substeps} rather than regenerating the complete response. Third, the inspectable program and execution trace allow failures to be localized to particular requirements and explicitly reported. A runtime executes the program but does not determine its decomposition, validators, or repair policy. This separates the synthesis of the execution structure from producing the full answer in a single monolithic pass.

  \proginf{} expands the execution semantics of an inference call, not the operational scope of an endpoint. It targets bounded requests that endpoints already receive, rather than the persistent, open-ended tasks orchestrated by general-purpose agent harnesses~\citep{yang2024sweagent,wu2023autogen}. Each generated program is scoped to one request and carries no persistent memory or goals across requests. %

\subsection{Contributions}

\begin{enumerate}
\item We formulate \emph{Programmatic Inference}, in which a
language model compiles a bounded natural-language request into
an executable, request-specific program.  The model synthesizes
the complete program, including any decomposition,
instruction-derived validators, and localized repair logic.

\item We develop a two-stage training procedure for adapting
language models into program generators through supervised
fine-tuning and GRPO. The reward prioritizes passing programs
and uses Pareto dominance to compare programs with the same
pass status across execution, output-quality, and
program-quality signals.

\item We evaluate program generators based on a pair of 3B and 8B models on seven
instruction-following benchmarks and three capability probes.
Across these benchmarks
Comparisons with direct generation, answer training on matched
instructions, prompted programs, and refinement and agent
baselines establish aggregate gains at both sizes.
On instruction following, \proginf{} at 3B is comparable to the
base 8B model answering directly (Table~\ref{tab:xexec-3b-main}). Task-level
analyses identify where programs help and characterize the
structures they generate.

\item We isolate the contribution of validation and repair by
comparing execution without validation, validation-guided repair,
rejection sampling, Best-of-$N$, whole-program re-execution, and
program regeneration. We measure their benchmark-score gains
and token costs, and test whether fixed programs benefit from
a larger executor without further generator training.
\end{enumerate}

\section{Problem Formulation}

\lstdefinestyle{workedpython}{
  language=Python,
  basicstyle=\ttfamily\scriptsize,
  keywordstyle=\color{blue!60!black}\bfseries,
  stringstyle=\color{green!35!black},
  commentstyle=\color{black!50}\itshape,
  emph={Requirement,RepairTemplateStrategy,simple_validate,instruct},
  emphstyle=\color{magenta!55!black},
  columns=fullflexible,
  keepspaces=true,
  breaklines=true,
  showstringspaces=false,
  upquote=true,
  frame=single,
  framesep=2pt,
  framerule=0.3pt,
  rulecolor=\color{black!25},
  aboveskip=2pt,
  belowskip=2pt,
  escapechar=@
}

\begin{figure*}[!tbp]
\small
\newcommand{\hlcheck}[1]{%
  \smash{\setlength{\fboxsep}{0.6pt}%
    \colorbox{yellow!45}{\ttfamily\scriptsize #1}}}

\noindent\textbf{Instruction (FollowBench).}
\emph{``Please, summarise the book `Harry Potter and the Deathly Hallows'
\textbf{in two paragraphs}. Each paragraph should succinctly encapsulate
the main points, comprising \textbf{no more than five sentences}, with
\textbf{each sentence not exceeding twenty words}.''}

\smallskip
\noindent\textbf{\mprog{} generated by \proginf{} (8B).}
Read down the left code column, then down the right.
Yellow marks the word-limit check.

\smallskip
\noindent
\begin{minipage}[t]{0.485\textwidth}
\vspace{0pt}
\begin{lstlisting}[style=workedpython]
import re

def validate_two_paragraphs(text):
    paragraphs = [p for p in text.strip().split("\n\n") if p.strip()]
    if len(paragraphs) != 2:
        return (False, f"Expected exactly 2 paragraphs, found {len(paragraphs)}")
    return (True, "")

def validate_sentences_per_paragraph(text):
    paragraphs = [p for p in text.strip().split("\n\n") if p.strip()]
    for i, para in enumerate(paragraphs, 1):
        sentences = [s for s in re.split(r'[.!?]+', para) if s.strip()]
        if len(sentences) > 5:
            return (False, f"Paragraph {i} has {len(sentences)} sentences, exceeds 5")
    return (True, "")

@\hlcheck{\textcolor{blue!60!black}{\textbf{def}} validate\_words\_per\_sentence(text):}@
    paragraphs = [p for p in text.strip().split("\n\n") if p.strip()]
    for i, para in enumerate(paragraphs, 1):
        sentences = [s for s in re.split(r'[.!?]+', para) if s.strip()]
        for j, s in enumerate(sentences, 1):
            wc = len(s.split())
            @\hlcheck{\textcolor{blue!60!black}{\textbf{if}} wc \textgreater{} 20:}@
                return (False, f"Paragraph {i}, sentence {j} has {wc} words, exceeds 20")
    return (True, "")
\end{lstlisting}
\end{minipage}\hfill
\begin{minipage}[t]{0.485\textwidth}
\vspace{0pt}
\begin{lstlisting}[style=workedpython]
summary_requirements = [
    Requirement(
        "The response must be a two-paragraph summary of the book \"Harry Potter and the Deathly Hallows\".",
        # semantic check only
    ),
    Requirement(
        "The response must contain exactly two paragraphs.",
        validation_fn=simple_validate(validate_two_paragraphs),
    ),
    Requirement(
        "Each paragraph must contain no more than five sentences.",
        validation_fn=simple_validate(validate_sentences_per_paragraph),
    ),
    Requirement(
        "Each sentence must contain no more than twenty words.",
        validation_fn=simple_validate(validate_words_per_sentence),
    ),
]

summary = m.instruct(
    "Please, summarise the book \"Harry Potter and the Deathly Hallows\" in two paragraphs. Each paragraph should succinctly encapsulate the main points, comprising no more than five sentences, with each sentence not exceeding twenty words.",
    requirements=summary_requirements,
    strategy=RepairTemplateStrategy(loop_budget=3, requirements=summary_requirements),
).value

result = summary
\end{lstlisting}
\end{minipage}

\smallskip
\noindent
\begin{minipage}[t]{0.485\textwidth}
\textbf{Execution.} The summary requirement is model-judged;
the three structural checks run on each attempt.

\smallskip
\textbf{1 rejected:} ``Paragraph 1, sentence 1 has 27 words, exceeds 20.''\\
\textbf{2 rejected:} ``Paragraph 1, sentence 1 has 26 words, exceeds 20.''\\
\textbf{3 accepted:} All checks pass; longest sentence: 20 words.
\end{minipage}\hfill
\begin{minipage}[t]{0.485\textwidth}
\textbf{Final answer (opening).}
\emph{Harry Potter and the Deathly Hallows follows Harry, Ron, and
Hermione as they search for and destroy Voldemort's remaining
Horcruxes. They face numerous dangers and losses, deepening their
resolve to defeat the Dark Lord.} \ldots

\smallskip
\textbf{Direct (Granite-4.1-8B).} One sentence has 23 words in run~1
and 21 in run~2; FollowBench fails both answers.
\end{minipage}

\caption{An instruction from FollowBench \cite{jiang2024followbench} and its generated \mprog{}.
The first two attempts fail the highlighted word-limit check;
the third passes every check and the benchmark. Direct exceeds
the word limit in both runs.}
\label{fig:worked}
\end{figure*}

Given a natural-language instruction $x$, conventional inference uses a
language model to generate an answer directly. Our task instead is to
generate a request-specific program $p$ and execute it to produce the
answer:
\[
p = G(x), \qquad y = \operatorname{Execute}(p).
\]
The program expresses deterministic computation in Python and delegates
language-dependent operations to model calls. It may decompose the request
into substeps, check intermediate results, and retry failed calls.
The generator determines this structure; the runtime executes the
generated program and returns its final output $y$. 

\section{Method}

\subsection{The generated program}
\label{sec:program}
We train a LoRA adapter on a frozen base language model to create
the \emph{program generator} (Section~\ref{sec:learning}).
The same base model, without the adapter, serves as the
\emph{executor} that answers the program's model calls.

We implement Programmatic Inference using Mellea, an open-source
Python library that combines model calls with requirements,
validation, and retry strategies~\citep{mellea}.
Using an existing API library lets us focus on learning to generate programs
rather than developing a custom runtime.
An \mprog{} is a Python program that calls the executor through
this API, imports only from the standard library, and assigns its
final answer to \texttt{result}, which the runtime returns. Figure~\ref{fig:worked} shows a complete example.

Each model call can carry checks for its own output.
The program delegates a subtask through \texttt{m.instruct},
where \texttt{m} is the Mellea session supplied by the runtime,
and can attach requirements and a repair policy.
A \texttt{Requirement} expresses a natural-language condition,
such as ``at most five sentences per paragraph''.
The program can attach Python validators for deterministic
conditions, such as counts and formats, or use the executor
as a judge for semantic conditions.
The repair policy, \texttt{RepairTemplateStrategy}, retries
the associated call with feedback explaining the failed checks,
until all checks pass or the attempt budget is exhausted.
Repair keeps the program and its checks fixed and can retain
completed work from other calls.
The runtime enforces sandbox and resource limits.

\noindent{\bf What a good program does:} %
{A good \mprog{} decomposes the instruction, performs
deterministic operations such as counting, arithmetic, sorting, formatting in
Python and delegates comprehension, extraction, and generation to
\minstruct{}. It attaches constraints
to the calls producing the constrained text, using Python checks for
deterministic constraints and model judges for semantic ones.} The answer is computed at execution time and not hard-coded.

\subsection{Learning programs}
\label{sec:learning}

{We train the program generator in two stages: supervised fine-tuning on
instruction--program pairs, followed by GRPO~\citep{shao2024grpo}. Both stages update only the LoRA adapter \citep{hu2022lora}, keeping the base model frozen.}%

\noindent{\bf Supervised fine-tuning:}
We train a rank-128 LoRA adapter for one epoch using 34{,}235
instruction--program pairs for the 3B model and 24{,}235 for the
{We generate the synthetic pairs with
GPT-OSS-120B~\citep{openai2025gptoss}, execute the candidate programs, and
filter them for both program and output quality.} The data covers instruction following, deterministic
computation, multi-turn requests, and tasks requiring rules or
output patterns to be inferred from examples. %

\noindent{\bf GRPO:}
\label{sec:reward}
Starting from the SFT model, we train a second LoRA adapter using
GRPO~\citep{shao2024grpo}, sampling $G=8$ programs per instruction.
Training uses 9{,}600 synthetic instructions under the same system
prompt as SFT. Each sampled program is evaluated for execution,
output quality, and program quality. Rather than combining these
evaluations into a weighted sum, we compare programs within their
group and reward each program according to its wins and losses.
This Copeland-style aggregation is related to the pairwise actor
rewards of SERL~\citep{ou2025serl}. Only the program generator is
trained; the executor and judges remain fixed.

\noindent{\bf Evaluation signals:}
Each program $k$ receives a vector $s_k$ of evaluation signals,
with higher values always better. An execution signal distinguishes
crashes, empty outputs, and nonempty outputs. An output judge checks
accuracy, completeness, constraint satisfaction, and format. A program
judge checks whether the program uses Python for deterministic work,
delegates semantic work to model calls, avoids hard-coded answers,
and faithfully represents and checks the instruction's constraints.
Both are deployed using GPT-OSS-120B. 

We also assign each program a binary pass status $\pi_k$, based on
output-quality judgements and the applicable program-construction
checks. This status determines which programs meet the conditions
for passing the instruction. Appendix~\ref{app:reward} specifies
the exact signals and pass conditions.

\noindent{\bf Comparison and reward:}
We compare programs generated for the same instruction. A passing
program always beats a non-passing program. When both pass or both
fail, one beats the other only if it is at least as good on every
evaluation signal and strictly better on at least one. This is
Pareto dominance~\citep{deb2002nsga2}. Formally,
\begin{equation}
\begin{aligned}
a \succ b \iff{} & \pi_a > \pi_b \\
  \lor{} & \bigl(\pi_a = \pi_b \land s_a \geq s_b
                 \land s_a \neq s_b\bigr),
\end{aligned}
\label{eq:order}
\end{equation}
where $s_a \geq s_b$ means that $a$ is at least as good as $b$ on
every signal. If the signals are identical, or each program is
better on some signals and worse on others, neither wins.

Let $W_k$ count the other programs that program $k$ beats and $L_k$
those that beat it. Its reward is
\begin{equation}
r_k = \frac{W_k-L_k}{G-1}.
\label{eq:reward}
\end{equation}
Every win for one program is a loss for another, so rewards sum
to zero within the group and lie in $[-1,1]$. Pass status takes
priority over the individual signals. Among programs with the same
pass status, however, better performance on one signal cannot
compensate for worse performance on another. The resulting reward
avoids a weighted sum of the individual signals and is used in
the standard GRPO update.

\subsection{Hosting and endpoint interface}
\label{sec:endpoint}

{
A request passes through the endpoint in three steps. First, the
endpoint selects the program-generator LoRA on a vLLM host and
generates a request-specific Python program. Next, it executes the
program in a resource-limited sandbox, where calls made through
\minstruct{} are routed to the same base model without the LoRA.
Finally, it returns the answer together with the evidence behind it.}

{
The native \texttt{/api/program} response contains the answer,
generated program, execution status, and any error, plus model and
token usage, execution time, and a trace linking each model call to
its source location, attempts, requirement verdicts, and selected
output. This lets a caller locate failures, see what repair attempted,
and distinguish execution errors from checks still unsatisfied in a
returned answer. The caller can then accept, retry, or fall back. The
OpenAI-compatible \texttt{/v1/chat/completions} route returns the
answer and program with summary metadata.}

\section{Related Work}

Programmatic Inference connects work on instruction following, verification,
and programs that coordinate language-model calls. Table~\ref{tab:rw}
compares these approaches by how they construct the inference procedure,
incorporate checks, and recover from failures. Our approach trains a model
to generate a complete program for each instruction, including its model
calls, checks, and local repair logic.

\begin{table*}[t]
\centering
\scriptsize
\setlength{\tabcolsep}{3pt}
\begin{tabularx}{\textwidth}{@{}l l l l l X@{}}
\toprule
\textbf{Approach} & \textbf{Procedure author} & \textbf{Per instruction} &
\textbf{Checks at inference} & \textbf{Local recovery} &
\textbf{Main mechanism} \\
\midrule
ReAct/Reflexion/AutoGen & developer/model loop & partly & optional & loop-level &
Model actions and feedback are coordinated through an external loop~\citep{yao2023react,shinn2023reflexion,wu2023autogen}. \\
LMQL/DSPy/SGLang & developer/optimizer & usually no & optional & developer-defined &
Developers specify model-call programs that can be executed or optimized. \\
PAL/PoT/Faithful-CoT & model & yes & no & no &
Generated programs carry out intermediate reasoning and computation. \\
AutoIF/RLCF/RaR & training pipeline & no & no & no &
Verification and rubric feedback provide training supervision~\citep{dong2024autoif,viswanathan2025rlcf,gunjal2025rar}. \\
TICK/STICK & model & yes & checklist & whole-answer revision &
Generated checklists guide evaluation and revision. \\
Neuro-symbolic IF verification & model/system & yes & executable & checker-dependent &
Generated checking logic evaluates instruction constraints. \\
VeriMAP & planner & yes & Python/NL checks & failed node/replan &
A planner generates subtask dependencies and verification functions. \\
Meta-Harness & outer-loop optimizer & task/system & evaluation-driven & harness-level &
Development feedback guides search over harness code. \\
LLM-as-Code & developer & no & not central & program-defined &
Executable code controls an agent workflow. \\
\textbf{Ours} & \textbf{trained model} & \textbf{yes} &
\textbf{generated checks} & \textbf{failed call} &
A generated program combines model calls, checks, and local repair. \\
\bottomrule
\end{tabularx}
\caption{Related approaches to constructing, checking, and repairing
language-model computations. ``Per instruction'' indicates whether the
procedure is constructed for an individual request.}
\label{tab:rw}
\end{table*}

\noindent{\bf Verifiable instruction following:}
IFEval evaluates explicit instruction constraints using executable
checks~\citep{zhou2023ifeval}, and IFBench studies generalization to
held-out verifiable constraints~\citep{pyatkin2025generalizing}.
Several methods use such constraints to improve training:
Verifiable Format Control targets strict format
adherence~\citep{wang2025format}; FiGV synthesizes data through
fine-grained constraint generation and verification~\citep{liang2025figv};
and RECAST constructs instructions with multiple verifiable
constraints~\citep{guo2026recast}. DecIF synthesizes instruction-following
data through a decomposed generation pipeline~\citep{hui2026decif}. We build on this
connection between decomposition and verification by training the model
to generate an executable procedure whose checks remain active while
the answer is produced.

\noindent{\bf Verification and refinement:}
AutoIF uses execution feedback during self-play
training~\citep{dong2024autoif}. At inference time, TICK/STICK generates
checklists to guide evaluation and revision~\citep{cook2025tick},
while Self-Refine and Reflexion incorporate feedback into iterative
prompting loops~\citep{madaan2023selfrefine,shinn2023reflexion}.
Neuro-symbolic instruction-following verification generates executable
logic for checking constraints~\citep{su2026neurosymbolic}.
VeriMAP combines planning and verification: its planner produces subtask
dependencies and verification functions, and its coordinator retries
failed nodes~\citep{xu2025verimap}. Our approach brings model calls,
generated checks, and local recovery into a single executable program
produced by a trained compact model.

\noindent{\bf Programs and harnesses around language models:}
PAL, Program of Thoughts, and Faithful CoT generate programs that carry
out intermediate reasoning and
computation~\citep{gao2023pal,chen2023pot,lyu2023faithful}. Pseudo-code can also structure instruction following without serving
as an executed program. \citet{mishra2023pseudocode} study manually
written pseudo-code instructions as prompts, while
\citet{kumar2025pseudocode} train models to restate an instruction in
pseudo-code before answering. These works use pseudo-code to guide
generation; Programmatic Inference executes the generated program,
including checks that govern local repair.
LMQL, DSPy, and SGLang provide languages and frameworks for specifying,
optimizing, and executing programs of model
calls~\citep{beurerkellner2023prompting,khattab2023dspy,zheng2024sglang}.
Meta-Harness uses development feedback to search over external harness
code~\citep{lee2026metaharness}, while LLM-as-Code uses executable code
to control agent workflows~\citep{qi2026llmascode}.
In Programmatic Inference, the model generates the procedure for each
instruction, including the checks that guide its execution. Our
experiments examine whether repairing individual calls uses inference
compute more effectively than retrying the whole program.

\noindent{\bf Program synthesis with tests:}
CodeT, LEVER, Parsel, and self-debugging methods use generated tests,
execution feedback, or reranking to improve code generation and
reasoning~\citep{chen2023codet,ni2023lever,zelikman2023parsel,chen2024selfdebug}.
We apply program generation to producing natural-language answers that
satisfy an instruction. Because generated checks can be incomplete or
incorrect, we measure their effect through independently evaluated
final answers, alongside the program's execution and repair trace.

\noindent{\bf Execution traces:}
Work on agent auditability, trace representation, and failure localization
examines how execution records support accountability, monitoring, and error
attribution~\citep{nian2026auditable,pakhomov2026parsing,lin2026reflect}.
VeriMAP also records failed-node traces to support replanning.
Our programs expose requirement descriptions, model-call sites, check
outcomes, and retry histories. These records show how an answer was
produced and which checks remain unsatisfied; final-answer quality
is assessed separately.

\section{Experiments}
\label{sec:experiments}

We evaluate Programmatic Inference at two model sizes,
Granite-4.1-3B\footnote{\url{https://huggingface.co/ibm-granite/granite-4.1-3b}} and Granite-4.1-8B.\footnote{\url{https://huggingface.co/ibm-granite/granite-4.1-8b}} We first compare the learned
program policies with direct generation, answer fine-tuning,
prompted program generation, and iterative refinement and agent
baselines. We then examine which instructions benefit, what
programs the policies generate, and how validation and repair
affect answer quality and token cost. Finally, we execute the
3B policy's programs with an 8B executor to assess how their
performance changes with executor capacity.
\subsection{Setup}
\label{sec:exp-setup}

\noindent{\bf Models and reference:}
\emph{\proginf{} (3B)} and \emph{\proginf{} (8B)} are the program generators trained
as described in \S\ref{sec:learning}. Unless otherwise stated, each
policy's programs are executed by the base Granite model of the
same size. The reference, \emph{Direct}, is that model answering the
instruction directly; at each size it is the mean of two greedy runs,
used in every comparison.

\noindent{\bf Training and prompting baselines:}
We compare against answer-only fine-tuning on the same training
instructions and program generation using a base model without training. For \emph{Prompted programs (zero-shot)}, we prompt the released
model to generate programs without providing program examples.
\emph{Prompted programs (few-shot)} additionally provides a guide
to the interface and runtime limits, along with six
instruction--program examples.
Both prompted baselines execute their generated programs using
the same-size base model as the executor. 
\emph{Direct SFT} (D.\ SFT) fully fine-tunes the model on
GPT-OSS-120B answers to the same instructions used for program SFT
at each model size.

\noindent{\bf Refinement and agent baselines:}
We evaluate three baselines, each using the base model of its size
in every role, including judging:
\begin{itemize}[leftmargin=*,itemsep=2pt,topsep=2pt]
\item \textbf{Self-Refine}~\citep{madaan2023selfrefine} alternates
whole-answer evaluation and revision for up to three rounds, using
the output-judge prompt from training.
\item \textbf{Decompose--check--revise (DCR)} is our agent baseline
inspired by constraint decomposition and feedback-guided refinement
in DeCRIM and Divide-Verify-Refine~\citep{ferraz2024decrim,zhang2025dvr}.
A planner lists constraints and assigns up to three worker tasks;
a composer assembles their outputs. A critic identifies failed
requirements and the tasks to revise, for up to three rounds.
Constraints can carry exact checks selected from a fixed allowlist.
\item \textbf{Agent (model critic)} plans up to three worker tasks
and assembles their outputs. A model critic reviews the answer against
the instruction, identifies unmet requirements, and supplies feedback
to revise the responsible workers' outputs or the final assembly.
It allows up to three revision rounds and uses no executable checks.
\end{itemize}
The two agent configurations also differ in planner prompts, budgets,
and handling of malformed plans. Appendix~\ref{app:agents} gives
these settings and their relationship to the cited methods.
\providecommand{\nostar}{\phantom{$^{*}$}}
\definecolor{pibg}{RGB}{253,235,208}
\begin{table*}[t]
\centering
\footnotesize
\setlength{\tabcolsep}{2pt}
\renewcommand{\arraystretch}{0.95}
\resizebox{\textwidth}{!}{%
\begin{tabular}{@{}lccccccc@{\hspace{8pt}}>{\columncolor{pibg}}c@{\hspace{14pt}}ccccccc@{\hspace{8pt}}>{\columncolor{pibg}}c@{}}
\toprule
& \multicolumn{8}{c}{Granite-4.1-3B} & \multicolumn{8}{c}{Granite-4.1-8B} \\
\cmidrule(r){2-9}\cmidrule(l){10-17}

\shortstack{Benchmark\\\strut} & \shortstack{Direct\\\strut} & \shortstack{D.\ SFT\\\strut} & \shortstack{Prompt\\0-shot} & \shortstack{Prompt\\few-shot} & \shortstack{Self-\\Refine} & \shortstack{DCR\\\strut} & \shortstack{Agent\\\strut} & \shortstack{\proginf{}\\\strut} & \shortstack{Direct\\\strut} & \shortstack{D.\ SFT\\\strut} & \shortstack{Prompt\\0-shot} & \shortstack{Prompt\\few-shot} & \shortstack{Self-\\Refine} & \shortstack{DCR\\\strut} & \shortstack{Agent\\\strut} & \shortstack{\proginf{}\\\strut} \\
\midrule
\emph{Instruction following} & & & & & & & & & & & & & & & & \\
IFEval & 81.5 & 71.3\nostar{} & 18.1\nostar{} & 14.6\nostar{} & 78.4\nostar{} & 75.8\nostar{} & 77.6\nostar{} & \textbf{85.2$^{*}$} & 83.5 & 78.2\nostar{} & 10.2\nostar{} & 44.4\nostar{} & 83.9\nostar{} & 82.4\nostar{} & 83.7\nostar{} & \textbf{88.7$^{*}$} \\
IFBench & 31.7 & 21.0\nostar{} & 7.0\nostar{} & 4.0\nostar{} & 28.7\nostar{} & 36.3\nostar{} & 34.0\nostar{} & \textbf{41.3$^{*}$} & 29.7 & 22.0\nostar{} & 5.7\nostar{} & 20.3\nostar{} & 28.3\nostar{} & 33.7\nostar{} & 34.7$^{*}$ & \textbf{39.7$^{*}$} \\
FollowBench & 40.6 & 44.5$^{*}$ & 9.4\nostar{} & 15.8\nostar{} & 41.1\nostar{} & 37.3\nostar{} & 39.6\nostar{} & \textbf{48.2$^{*}$} & 50.0 & 48.9\nostar{} & 8.1\nostar{} & 35.5\nostar{} & 49.6\nostar{} & 48.2\nostar{} & 51.5\nostar{} & \textbf{54.9$^{*}$} \\
AgentIF & 18.3 & \textbf{25.7$^{*}$} & 3.1\nostar{} & 2.3\nostar{} & 17.8\nostar{} & 16.7\nostar{} & 17.7\nostar{} & 21.1$^{*}$ & 20.7 & \textbf{27.6$^{*}$} & 4.2\nostar{} & 5.2\nostar{} & 21.2\nostar{} & 20.5\nostar{} & 21.1\nostar{} & 23.6$^{*}$ \\
\plaideval{} & 5.0 & \textbf{7.3$^{*}$} & 1.7\nostar{} & 2.7\nostar{} & 4.7\nostar{} & 4.3\nostar{} & 5.3\nostar{} & 6.2\nostar{} & 7.0 & 7.2\nostar{} & 3.1\nostar{} & 3.8\nostar{} & 6.5\nostar{} & 6.0\nostar{} & 7.5\nostar{} & \textbf{8.2\nostar{}} \\
ManyIFEval & 47.0 & 31.3\nostar{} & 4.0\nostar{} & 3.4\nostar{} & 47.0\nostar{} & 44.4\nostar{} & 42.9\nostar{} & \textbf{54.9$^{*}$} & 55.6 & 38.4\nostar{} & 0.8\nostar{} & 8.2\nostar{} & 55.2\nostar{} & 53.6\nostar{} & 55.6\nostar{} & \textbf{63.0$^{*}$} \\
WildIFEval & 37.5 & \textbf{40.0$^{*}$} & 7.0\nostar{} & 15.7\nostar{} & 37.3\nostar{} & 37.5\nostar{} & 38.2\nostar{} & 37.8\nostar{} & 40.9 & 45.9$^{*}$ & 4.9\nostar{} & 29.5\nostar{} & 41.8\nostar{} & 45.5$^{*}$ & 45.3$^{*}$ & \textbf{46.4$^{*}$} \\
\emph{Capability probes} & & & & & & & & & & & & & & & & \\
FinanceReas. & 56.9 & 33.6\nostar{} & 18.9\nostar{} & 36.8\nostar{} & 57.3\nostar{} & 14.5\nostar{} & 17.4\nostar{} & \textbf{60.6$^{*}$} & 73.8 & 57.2\nostar{} & 56.3\nostar{} & \textbf{75.9$^{*}$} & 73.7\nostar{} & 71.8\nostar{} & 73.3\nostar{} & 75.0\nostar{} \\
CUTE & 62.5 & 60.9\nostar{} & 21.6\nostar{} & 52.4\nostar{} & 63.7\nostar{} & 65.5$^{*}$ & 64.2\nostar{} & \textbf{69.6$^{*}$} & 61.9 & 59.9\nostar{} & 19.4\nostar{} & \textbf{83.6$^{*}$} & 62.0\nostar{} & 69.2$^{*}$ & 71.0$^{*}$ & 75.4$^{*}$ \\
TreB (EM) & 13.4 & 10.1\nostar{} & 1.8\nostar{} & 4.2\nostar{} & 10.7\nostar{} & 14.3\nostar{} & 16.9$^{*}$ & \textbf{18.5$^{*}$} & 0.1 & 10.2$^{*}$ & 5.9$^{*}$ & 14.7$^{*}$ & 0.3\nostar{} & 7.1$^{*}$ & 5.6$^{*}$ & \textbf{19.0$^{*}$} \\
TreB (LLM) & 47.3 & \textbf{53.1$^{*}$} & 6.9\nostar{} & 13.5\nostar{} & 48.3\nostar{} & 45.1\nostar{} & 47.4\nostar{} & 47.0\nostar{} & 60.8 & 58.1\nostar{} & 21.6\nostar{} & 43.7\nostar{} & 61.8$^{*}$ & 60.5\nostar{} & \textbf{63.5$^{*}$} & 58.5\nostar{} \\
\midrule
Average, IF (7) & 37.4 & 34.5\nostar{} & 7.2\nostar{} & 8.3\nostar{} & 36.4\nostar{} & 36.0\nostar{} & 36.5\nostar{} & \textbf{42.1$^{*}$} & 41.0 & 38.3\nostar{} & 5.3\nostar{} & 21.0\nostar{} & 40.9\nostar{} & 41.4\nostar{} & 42.8$^{*}$ & \textbf{46.4$^{*}$} \\
Average, all (10) & 42.8 & 38.9\nostar{} & 9.8\nostar{} & 16.1\nostar{} & 42.4\nostar{} & 37.7\nostar{} & 38.4\nostar{} & \textbf{47.2$^{*}$} & 48.4 & 44.4\nostar{} & 13.4\nostar{} & 35.0\nostar{} & 48.4\nostar{} & 49.1\nostar{} & 50.7$^{*}$ & \textbf{53.3$^{*}$} \\
\bottomrule
\end{tabular}}
\caption{Main results (benchmark scores). Direct is the released Granite model answering directly; \proginf{} is the trained policy. The other baselines and \proginf{} are scored on the same benchmarks; each cell is the system's own score on that benchmark (D.\ SFT 8B on TreB: 998 of 1{,}000 tasks). $^{*}$: significantly better than Direct of the same size (paired bootstrap, 95\% CI excludes zero). Bold: highest score in the row. Macros: IF = the seven instruction-following benchmarks, all = all ten.}
\label{tab:main}
\end{table*}

\noindent{\bf Benchmarks:}
We evaluate on ten benchmarks in two groups:
\begin{itemize}[leftmargin=*,itemsep=2pt,topsep=2pt]
\item \textbf{Instruction following:}
IFEval~\citep{zhou2023ifeval},
IFBench~\citep{pyatkin2025generalizing}, FollowBench~\citep{jiang2024followbench},
AgentIF~\citep{qi2025agentif}, \plaideval{}~\citep{plaideval},
ManyIFEval~\citep{harada2025manyifeval}, and WildIFEval~\citep{lior2025wildifeval}.
\item \textbf{Capability Probes:}
FinanceReasoning~\citep{tang2025financereasoning} tests numerical
reasoning, CUTE~\citep{edman2024cute} tests character-level manipulation,
and TreB~\citep{li2025treb} tests table reasoning.
\end{itemize}
None of these benchmarks appear in training. \plaideval{} contains
1{,}300 satisfiable tasks; ManyIFEval, WildIFEval, CUTE, and TreB
use stratified subsamples of 1{,}000--1{,}500 tasks.

\noindent{\bf Metrics:}
We report each benchmark's native score: prompt-level strict accuracy
for IFEval, IFBench, ManyIFEval, and WildIFEval; HSR for FollowBench
(hard satisfaction averaged over constraint types within each level,
then over the five levels);
ISR\textsubscript{tot} for AgentIF; accuracy for FinanceReasoning and
CUTE; and both exact match and an LLM-judge score for TreB.
 and the output compliance score for PLAIDEval (the share of tasks whose final-answer requirements all pass its instance specific verifiers). The \emph{IF macro}
is the unweighted mean over the seven instruction-following benchmarks;
the \emph{all macro} covers all ten benchmarks and uses TreB's LLM-judge
score, counting TreB once. Token cost counts generated tokens from
program synthesis, executor calls, and in-loop judges, excluding
benchmark scoring.

\noindent{\bf Decoding and comparisons:}
Program generation, direct answers, and baseline calls use temperature~0.
Main \proginf{} results (Table~\ref{tab:main}) use executor temperature~0.7.
The repair and cross-executor experiments are ablations on the same
programs at temperature~0 with batch-invariant decoding; sampled repair alternatives use temperature~0.7 and three
seeds. Each program has a 300\,s execution limit. A timed-out program
is retried twice; persistent timeouts count as failures.
Score differences are paired over tasks, with 95\% bootstrap confidence
intervals from 2{,}000 resamples, stratified by benchmark for macros;
FollowBench tasks are resampled within each constraint-type and level cell.
Bold indicates an interval excluding zero. These intervals measure
task-sampling uncertainty, not variation across runs. %
Direct runs differ by up to about two points on individual metrics. %

\subsection{Main results}
\label{sec:exp-main}
\label{sec:exp-program}
\label{sec:exp-react}

\noindent{\bf Instruction-following gains persist across scales.}
\proginf{} improves the instruction-following macro by 4.7 points at 3B
and 5.3 at 8B (Table~\ref{tab:main}, Appendix Fig.~\ref{fig:interventions}).
 The similar gains across model sizes suggest that
learning to organize inference as a program benefits both the
smaller and larger executor. We examine which tasks account for
these gains in \S\ref{sec:exp-slices}.

\noindent{\bf Program training versus prompting and answer training:}
At 3B, zero-shot and few-shot prompted programs trail Direct by
30.2 and 29.0 points on the instruction-following macro; at 8B,
they trail by 35.8 and 20.0 points. The guide and examples narrow
the gap substantially at 8B but only slightly at 3B.

Direct SFT uses the same source instructions as program SFT, with
teacher-generated answers as targets. It falls 2.9 points below
Direct at 3B and 2.7 points below at 8B. Neither prompting the
released model to write programs nor answer-only training on the
same instructions reproduces \proginf{}'s instruction-following gains
at either size.

\noindent{\bf Refinement and agent baselines:}
At 3B, neither Self-Refine nor either agent improves over Direct
on the instruction-following macro. The DCR and model-critic
agents also lose 39.5--42.4 points on FinanceReasoning. At 8B,
Self-Refine and DCR remain approximately level with Direct,
while the model-critic agent improves by 1.7 points. Planning
and revision thus help in some configurations but not consistently
across sizes. \proginf{} gains on instruction following at both sizes;
the fixed-program ablations in \S\ref{sec:exp-repair} examine how
much its checks and retries contribute.
\begin{figure*}[t]
\centering
\includegraphics[width=0.8\textwidth]{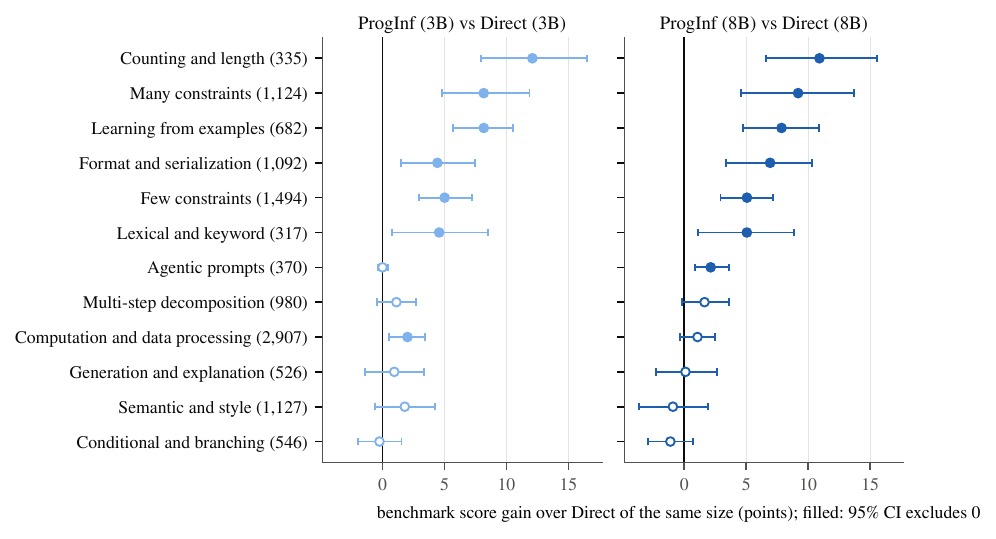}
\caption{Gain of \proginf{} over its own Direct baseline by task theme,
using native benchmark scores, for the 3B (left) and 8B (right)
models; each panel is relative to the Direct baseline of the same
size.
Error bars show 95\% confidence
intervals; filled markers indicate intervals excluding zero.
Themes pool benchmark slices (Table~\ref{tab:themes}); task counts in parentheses.}
\label{fig:themes-scale}
\end{figure*}

\noindent{\bf Capability probes:}
On CUTE, \proginf{} improves by 7.1 points at 3B and 13.6 at 8B.
Few-shot prompted programs gain 21.8 points at 8B, consistent
with character manipulation benefiting from Python execution
even without program training. FinanceReasoning improves by
3.7 points at 3B and 1.2 at 8B; only the 3B gain is statistically
significant. On TreB, exact match rises by 5.1 and 18.9 points
at 3B and 8B, respectively, while the LLM-judge score changes
by $-0.3$ and $-2.4$ points, neither significantly. The two
metrics give different views of the result: exact match measures
agreement with the reference, whereas LLM judging allows
variation in expression but introduces judgment uncertainty.

\begin{figure*}[t]
    \centering
    \includegraphics[width=0.78\textwidth]{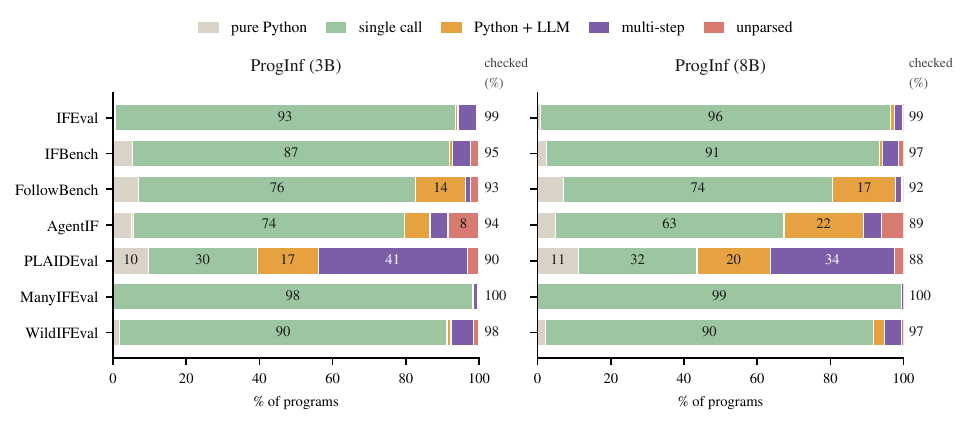}
    \caption{Program types by instruction-following benchmark.
    \emph{Single call}: one \texttt{m.instruct} site;
    \emph{Python + LLM}: its prompt is built from computed values or its
    output is processed in Python; \emph{multi-step}: several, chained,
    looped, or conditional calls. Values to the right of each bar give
    the percentage of parseable programs containing at least one check.}
    \label{fig:program-types}
    \end{figure*}
    
\subsection{Where programs help}
\label{sec:exp-slices}
\noindent{\bf Task themes:}
Figure~\ref{fig:themes-scale} shows the strongest gains on counting
and length requirements: 12.1 points for the 3B model and 10.9
for the 8B model. Lexical and format requirements also improve,
consistent with programs helping on explicitly checkable
constraints. Learning-from-examples tasks gain 8.2 and 7.8 points,
respectively, but remain difficult: scores rise from 5.6 to 13.8
for the 3B model and from 10.5 to 18.3 for the 8B model.

\noindent{\bf Difficulty:}
Gains show no consistent trend with difficulty. At both model sizes,
\proginf{} improves scores by about 5--6 points on tasks with either few
or many output checks, while the difficulty group with the largest gain
varies across benchmarks
(Appendix~\ref{app:difficulty}, Figure~\ref{fig:difficulty}).

\subsection{Analysis of programs}
\label{sec:exp-programs}
\subsubsection{Program structure}
Figure~\ref{fig:program-types} classifies the programs generated
across all evaluation benchmarks by how they combine model calls
and Python computation. About 75\% of instruction-following
programs at each size have one \texttt{m.instruct} call site.
A single site can still carry generated requirements and a
repair strategy, and can invoke the executor multiple times
at runtime. The mix varies by benchmark: on \plaideval{},
57\% of 3B programs and 54\% of 8B programs combine Python
with model outputs or use multiple call sites.
\begin{figure*}[t]
    \centering
    \includegraphics[width=0.85\textwidth]{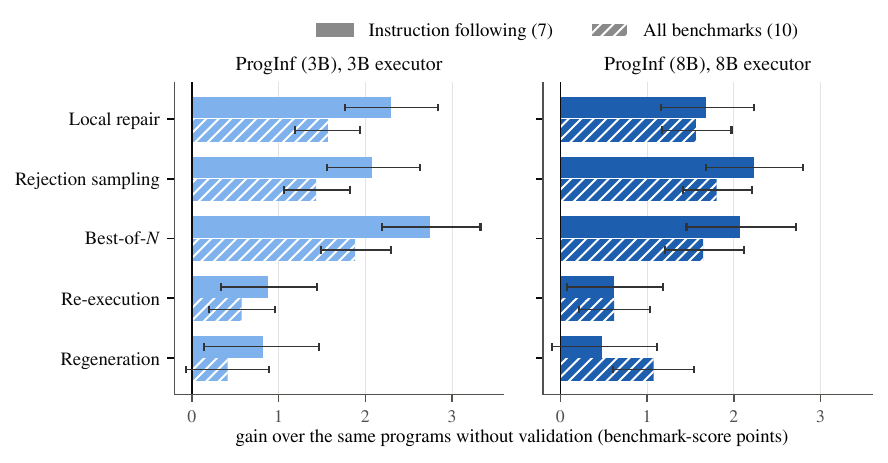}
    \caption{Native benchmark-score gains over execution without
    validation, for \proginf{} (3B) and \proginf{} (8B) with same-size executors.
    Left: \proginf{} (3B); right: \proginf{} (8B), each relative to
    its own programs without validation. Solid bars: instruction-following
    macro; hatched bars: all-ten macro.
    Error bars show 95\% paired bootstrap confidence intervals;
    sampled strategies are averaged over three seeds.
    Regeneration replaces the program.}
    \label{fig:strategies}
    \end{figure*}
 
\begin{figure*}[t]
    \centering
    \includegraphics[width=0.85\textwidth]{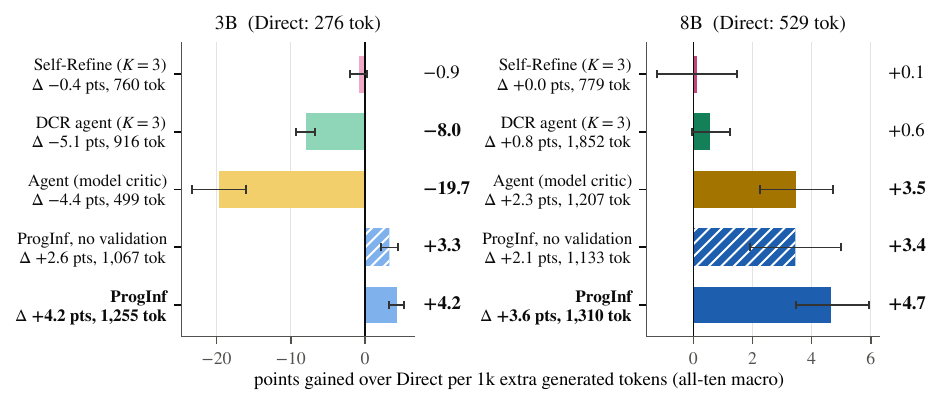}
    \caption{Score gained per generated token, for the methods that
    add inference-time compute to the released model: all-ten
    benchmark-score gain over Direct of the same size divided by the
    extra generated tokens per task (per 1k tokens), for 3B (left) and
    8B (right). Negative values mean worse than Direct. Labels give
    the gain ($\Delta$, points) and the tokens per task. Error bars:
    95\% confidence interval of the gain, divided by the extra tokens;
    bold values: interval excludes zero. Self-Refine and DCR use three
    revision rounds; \proginf{} uses local repair (no validation:
    the same programs without checks). Points come from the repair
    ablation (\S\ref{sec:exp-repair}), so gains differ slightly from
    Table~\ref{tab:main}. Every strategy and round is
    shown in Figure~\ref{fig:frontier-scale}.}
    \label{fig:ptcost}
    \end{figure*}

\subsubsection{Validation, repair, and token cost}
\label{sec:exp-repair}
\label{sec:exp-cost}
 \begin{table*}[t]
\centering
\footnotesize
\setlength{\tabcolsep}{2.4pt}
\resizebox{\textwidth}{!}{%
\begin{tabular}{@{}lrrrrrrr|rrrr|rr@{}}
\toprule
& \multicolumn{7}{c|}{Instruction following} & \multicolumn{4}{c|}{Capability probes} & \multicolumn{2}{c}{Macro} \\
Model & \shortstack{IF\\Eval} & \shortstack{IF\\Bench} & \shortstack{Follow\\Bench} & \shortstack{Agent\\IF} & \shortstack{PLAID\\Eval} & \shortstack{Many\\IFEval} & \shortstack{Wild\\IFEval} & \shortstack{Finance\\Reas.} & \shortstack{\\CUTE} & \shortstack{TreB\\EM} & \shortstack{TreB\\LLM} & IF & All \\
\midrule
Direct (8B) & 83.5{\tiny$\pm$0.3} & 29.7{\tiny$\pm$0.3} & 50.0{\tiny$\pm$0.3} & 20.7{\tiny$\pm$0.7} & 7.0{\tiny$\pm$0.5} & 55.6{\tiny$\pm$0.3} & 40.9{\tiny$\pm$0.2} & 73.8{\tiny$\pm$0.1} & 61.9{\tiny$\pm$0.4} & 0.1{\tiny$\pm$0.0} & 60.8{\tiny$\pm$0.1} & 41.0 & 48.4 \\
\midrule
\proginf{} (3B gen.\ $\rightarrow$ 3B exec.) & +1.9 & \textbf{+11.7} & -2.6 & +0.8 & -0.7 & \textbf{-2.9} & \textbf{-3.4} & \textbf{-13.2} & \textbf{+8.1} & \textbf{+18.4} & \textbf{-13.6} & +0.7 & \textbf{-1.4} \\
\proginf{} (3B gen.\ $\rightarrow$ 8B exec.) & -0.6 & \textbf{+7.0} & +2.4 & +1.7 & -0.8 & +2.1 & +2.2 & \textbf{-13.1} & \textbf{+8.5} & \textbf{+16.3} & \textbf{-8.3} & \textbf{+2.0} & +0.1 \\
\proginf{} (8B gen.\ $\rightarrow$ 8B exec.) & +1.2 & \textbf{+8.3} & \textbf{+4.4} & \textbf{+3.3} & +1.2 & +1.3 & \textbf{+5.4} & +1.2 & \textbf{+13.7} & \textbf{+19.1} & \textbf{-3.4} & \textbf{+3.6} & \textbf{+3.6} \\
\bottomrule
\end{tabular}}
\caption{Native benchmark scores when the executor changes. Direct (8B): absolute, mean of two greedy runs, $\pm$ half their difference. \proginf{} rows: paired difference from Direct (8B), in points; \textbf{bold}: 95\% CI excludes zero. All three \proginf{} rows are local-repair runs at executor temperature~0; the two 3B-generator rows execute the same programs. FollowBench: HSR. IF averages the seven instruction-following benchmarks; All averages ten, counting TreB once by its LLM-judge score.}
\label{tab:xexec-3b-main}
\end{table*}

To measure the contribution of the programs' checks, we hold each
program fixed and vary how its requirements guide execution.
Without validation, each call runs once; its requirement descriptions
remain in the prompt, but the checks are not run. Local repair
retries a rejected call with feedback, rejection sampling
retries it without feedback until a sample passes or the budget is
exhausted,  Best-of-$N$ uses the full budget and selects using the best based on the
checks. We also compare whole-program re-execution and program
regeneration on tasks where repair was triggered. Initial calls
and local repair use temperature~0; sampled alternatives use
temperature~0.7 and three seeds. Results below are given in
3B/8B order.

\noindent{\bf Effect of repair:}
Local repair improves the instruction-following macro by
2.3/1.7 points over execution without validation, and the
all-ten macro by 1.6/1.6 points
(Figure~\ref{fig:strategies}). Because the program is fixed,
these gains come from using its checks and retries during
execution. ManyIFEval gains 4.1/3.9 points, while
FinanceReasoning is essentially unchanged
(Tables~\ref{tab:repair-3b} and~\ref{tab:repair-sig-full}).
Repair can act on failures detected by the existing program. Note that
it does not revise the program's interpretation of the request.

\noindent{\bf Score and token cost:}Among the inference-time methods, \proginf{} delivers the
largest score gain per additional generated token at both model
sizes (Figure~\ref{fig:ptcost}). Relative to Direct, it gains
4.2 points per 1,000 extra tokens for the 3B model and 4.7 for
the 8B model. For the 8B model, the model-critic agent gains
3.5 points per 1,000 extra tokens, while Self-Refine and DCR
gain at most 0.6. For the 3B model, all other methods score
below Direct.
We separately compare repair strategies against execution without
repair, with slash-separated values reporting results for the
3B and 8B models, respectively.
Across all ten benchmarks, local repair improves the macro-average
by 1.6/1.6 points, compared with 1.4/1.8 for rejection sampling
and 1.9/1.6 for Best-of-$N$.
Local repair uses about 188/175 additional generated tokens per
task, versus 319/322 for rejection sampling and 495/631 for
Best-of-$N$
(Figure~\ref{fig:frontier-scale} in
Appendix~\ref{app:repair-full}).
Whole-program re-execution and regeneration yield smaller gains:
0.6/0.6 and 0.4/1.1 points, respectively.
Local repair thus achieves gains comparable to rejection sampling
and Best-of-$N$ with fewer additional generated tokens.
Token counts include program synthesis, executor calls, and
in-loop judging, but exclude benchmark scoring.

\subsection{Changing the executor}
\label{sec:exp-xexec}

We execute the same \proginf{} (3B) programs with Granite-4.1-3B and
Granite-4.1-8B, holding the programs and repair settings fixed
at temperature~0 (Table~\ref{tab:xexec-3b-main}). Moving to the
8B executor raises the instruction-following macro by 1.3 points
and the all-ten macro by 1.5 points. The programs thus benefit
from a larger executor without retraining or regeneration.

\noindent{\bf Effects vary by benchmark:}
With the 8B executor, the 3B-generated programs exceed 8B Direct
by 2.0 points on instruction following and are approximately
level with it on the all-ten macro. The executor change improves
FollowBench, ManyIFEval, and WildIFEval, but lowers IFEval and
IFBench. FinanceReasoning remains about 13 points below 8B
Direct with either executor. Because the programs and their
Python computations are unchanged, a larger executor alone
does not remove that gap.
\section{Discussion and Future directions}
\label{sec:discussion}

Programmatic Inference turns a bounded request into an executable,
request-specific procedure. The generated program can combine model
calls with Python computation, check instruction-derived requirements,
and repair a failed call while retaining other work. Its source and
execution trace expose which checks ran, what failed, and how the final
answer was selected. This makes the inference procedure both adaptable
to the request and inspectable by its caller.

The experiments show the value of this structure at two model sizes (3B and 8B):
\proginf{} improves instruction following over Direct by 4.7 points at 3B
and 5.3 at 8B. Holding programs fixed, validation-guided repair adds
2.3 and 1.7 points, respectively, with fewer generated tokens than
the broader sampling strategies tested here. Executing 3B-generated
programs with an 8B model provides further gains without retraining
their generator. Together, these results support learned program
construction, local recovery, and separation of program generation
from execution as useful parts of an inference endpoint.

We would like to extend Programmatic Inference to bounded tool use.
Generated programs could call tools and check their results within the
same execution procedure, as in Programmatic Tool
Calling~\citep{anthropic2025ptc}. Alternatively, an outer harness
could manage tools and invoke the Programmatic Inference endpoint for
subrequests that benefit from explicit checks and repair. We also
plan to study a lightweight router that chooses Direct or program
execution per request. Together, these extensions could bring
verification into broader workflows while avoiding program overhead
when a direct answer suffices; we would measure their effects on
answer quality, tokens, and latency.

\section*{Limitations}

The program's checks are generated from the instruction. An omitted
requirement cannot trigger repair, and a Python validator can enforce
an incorrect interpretation. Model-judged requirements can also share
the executor's errors. The trace makes these checks and their outcomes
visible, but passing them does not establish that every requirement in
the original instruction was satisfied.

Generated-token counts capture inference effort, but end-to-end cost
also depends on latency, batching, hardware utilization, and sandbox
and validation overhead. These deployment costs require direct
measurement, particularly for programs with dependent calls.

\section*{Acknowledgments}

We thank Bo Wu, Tulio Coppola Paronetti, and Kristjan Greenewald for
discussions and early experiments in Mellea~\citep{mellea}

\bibliography{custom}

\clearpage
\appendix
\section{Training details}
\label{app:reward}

\noindent{\bf Program SFT.} LoRA rank 128, $\alpha=256$, dropout 0.05, on the
released Granite-4.1 model of each size; learning rate $10^{-4}$, batch 128,
one epoch, maximum sequence length 16{,}384.

\noindent{\bf GRPO.} LoRA rank 128, $\alpha=256$, on the SFT model; 80 instructions
$\times$ 8 rollouts per step; a 120-step run is one pass over the 9{,}600
instructions (Table~\ref{tab:train-config} gives the step used at each size). Learning rate
$3{\times}10^{-5}$, constant; KL coefficient 0.06 (low-variance estimator);
sequence-mean token-mean loss aggregation; rollout temperature 1.0, top-$p$ 1.0;
maximum prompt 4{,}096 and response 8{,}192 tokens; one update epoch per batch,
clip ratio 0.2, AdamW with weight decay 0.01 and no warm-up (verl defaults), gradient clipping 1.0.
LoRA (SFT and GRPO) is applied to all attention and MLP projections. Advantages are the group's rewards divided by their standard
deviation (the group mean is zero), with a KL penalty to the SFT policy.

\begin{table}[t]
\centering
\small
\resizebox{\columnwidth}{!}{%
\begin{tabular}{@{}lrr@{}}
\toprule
 & 3B & 8B \\
\midrule
Base model & Granite-4.1-3B & Granite-4.1-8B \\
SFT pairs & 34{,}235 & 24{,}235 \\
GRPO instructions & 9{,}600 & 9{,}600 \\
GRPO step used (of 120) & 120 & 100 \\
Instructions seen in GRPO & 9{,}600 & 8{,}000 \\
Executor in training and evaluation & Granite-4.1-3B & Granite-4.1-8B \\
\bottomrule
\end{tabular}}
\caption{Per-size training configuration. All other SFT and GRPO settings are shared.}
\label{tab:train-config}
\end{table}

\noindent{\bf Reward statistics.} Over the 51{,}200 general rollouts of steps 1--100
of the 8B GRPO run,
28.6\% of ordered sibling pairs are decided by the pass test, 30.9\% by Pareto
dominance, 40.2\% are ties and 0.3\% involve a program without a pass status;
11.4\% of programs receive a reward of exactly zero. Of the 17{,}094 passing
programs on instructions the base model solves ($d{=}1$), 0.9\% are judged to
hard-code the answer. Programs without a pass status stay between 0.0\% and
0.6\% in every 10-step block.

\noindent{\bf Reward signals.} Table~\ref{tab:signals} lists the 15 signals. All are
binary except execution (three levels) and the two enforcement rates ($[0,1]$).

\begin{table}[t]
\small
\begin{tabularx}{\columnwidth}{@{}l X@{}}
\toprule
Signal & What it checks \\
\midrule
\multicolumn{2}{@{}l}{\emph{Execution (computed directly)}} \\
Execution & crashed / ran with empty output / ran with output \\
\midrule
\multicolumn{2}{@{}l}{\emph{Output judge (instruction and final output)}} \\
Accurate & the logic and facts are sound \\
Complete & the response addresses the entire instruction \\
Constraints & the instruction's constraints are respected \\
Formatting & the requested format is used \\
\midrule
\multicolumn{2}{@{}l}{\emph{Program judge (instruction and program)}} \\
Python for deterministic work & arithmetic, counting, sorting, exact matching and value-based branches are done in Python \\
Model for semantic work & comprehension, extraction, classification, generation and meaning-based decisions are done by \minstruct{} \\
No echo call & a value already computed in Python is returned directly, not passed back through a model call \\
No hard-coded answer & the output is derived from inputs and computation \\
Validators check the constraint & at least one requirement is present, and none asserts a specific expected answer \\
All branches & a conditional instruction has every branch implemented and decided at run time \\
Faithful requirements & each requirement states an instruction constraint without loosening or narrowing it \\
No contradicting requirement & no invented requirement conflicts with the instruction \\
Deterministic enforcement & share of the instruction's deterministic constraints the program checks \\
Subjective enforcement & share of its subjective constraints the program checks \\
\bottomrule
\end{tabularx}
\caption{Reward signals. Both judges are GPT-OSS-120B.}
\label{tab:signals}
\end{table}

\noindent{\bf Pass test.} Let $p_k \in \{0,1\}$ be whether a separate execution
of program $k$ yields an output that at least two of three independent
judgements find meets all four output-quality checks. Let $d \in \{0,1\}$ be the
same three-judgement test applied to the released model of the same size
answering the instruction directly (computed once per instruction), and
$h_k \in \{0,1\}$ whether the program judge's single call on the program finds
all three of Python for deterministic work, the model for semantic work, and no
hard-coded answer (Table~\ref{tab:signals}). Program $k$ \emph{passes} if
\begin{equation}
\pi_k = p_k \land (d \lor h_k) .
\label{eq:pass}
\end{equation}
Because passing requires a majority verdict on an execution separate from the
one that yields the signals, the reward favours programs that succeed reliably
rather than on one lucky run. The construction requirement applies only where
the base model fails ($d{=}0$), where hard-coding or answering everything in one
model call is most tempting.

\noindent{\bf Reward details.} The direct answer behind $d$ is the base model
answering the raw instruction at temperature 0. A program whose temperature-0
run crashed or produced no output has $p_k{=}0$ without the separate pass-test
execution. For general instructions, if $d$ is unavailable (0.3\% of
instructions) or a judge or execution call fails during the pass test, the
program has no pass status, and every pair involving it, including pairs with a
passing program, is decided by dominance alone; an infrastructure failure in the
pass test is never counted as a fail. The signals use one judgement of the
temperature-0 run; a failed judge call there scores that signal 0. The program
judge sees the program with its leading comment lines removed; the code itself
is unchanged. The pass test's execution uses executor temperature 1. For the
enforcement rates, the program judge lists the instruction's constraints, labels
each deterministic or subjective, and checks whether the program enforces it. An
enforcement rate is 1 when the instruction has no constraint of that kind.

\FloatBarrier
\section{System prompt}
\label{app:sp}

The fixed system prompt used for SFT, GRPO and inference.

\begin{lstlisting}[style=prompt]
You write Python programs that orchestrate a small LLM via `m.instruct()` and deterministic Python logic to satisfy a user instruction. The program runs on a different machine — generate output at runtime; never hardcode answer text.

These names are pre-defined in the execution environment (do not import or reassign):

- `m`: a Mellea session connected to a small LLM.
- `m.instruct(description, *, requirements=None, strategy=None, return_sampling_results=False)`: sends `description` to the LLM. Each Requirement's description is auto-appended as a rule. With a RepairTemplateStrategy, validation runs after generation and failed Requirements (with validator reasons) are appended to the next attempt. The result has a `.value` attribute (the output string). When `return_sampling_results=True`, `.value` is the best attempt seen (passing if any, else the last).
- `Requirement(description, validation_fn=None)`: one rule. `description` is shown to the LLM in both the initial prompt and on repair turns. Wrap deterministic checks with `simple_validate`. For a semantic constraint — for example: meaning, tone, topic, quality, style, persona, and other such properties — pass ONLY the description with NO validation_fn, and Mellea validates it with LLM-as-a-judge, e.g. `Requirement("Response must stay on the theme of safety.")`.
- `simple_validate(fn)`: wraps a callable taking the output string and returning `bool` or `(bool, reason)`. The callable MUST return a real Python `bool` — wrap with `bool(...)` if unsure.
- `RepairTemplateStrategy(loop_budget, requirements)`: drives up to `loop_budget` attempts; on each failure, failed-Requirement descriptions and reasons are appended to the next prompt so the LLM knows what to fix.

Rules:
- `m.instruct` is stateless — every call must include all needed context inline. Never say "rewrite the above" without embedding the actual text.
- All semantic content must come from `m.instruct` at runtime. No hardcoded answer text. String literals are allowed only as prompts, Requirement descriptions, format templates, or short structural elements (headers, separators).
- Use `Requirement` + `simple_validate` for hard constraints (counts, formats, forbidden words, structure). Write Requirement descriptions as full natural-language sentences ("Response must be exactly 5 sentences."), not labels.
- Don't write your own retry loop or best-attempt tracker around `m.instruct` — `RepairTemplateStrategy` retries automatically and `.value` is the best attempt.
- Never raise exceptions or call `sys.exit`. If all attempts fail, use `.value` and continue.
- Decompose complex tasks into multiple `m.instruct` calls and assemble the parts in Python.
- Standard library only. No external packages.
- Assign the final string to `result`.
- Output ONLY Python code. No markdown fences, no explanation.
\end{lstlisting}

\FloatBarrier
\section{Baselines}
\label{app:agents}

\noindent{\bf Self-Refine.} Following \citet{madaan2023selfrefine}, turn~0 is the
Direct call (same system and user turns, temperature~0, 8{,}192 output tokens).
An output judge then checks the answer, using the output-judge prompt of our
training reward with the released model of the same size as judge. The answer is
accepted when the judge marks it complete, constraint-following, correctly
formatted and accurate. Otherwise the model receives the failed requirements and
the judge's analysis as the next user turn, keeps the trajectory in context, and
rewrites the full answer, for at most $K{=}3$ revisions. A revision identical to
the previous answer reuses its verdict. Judge system prompt and template:
\begin{lstlisting}[style=prompt]
You are an expert Quality Assurance AI.
Your task is to evaluate an [AI RESPONSE] against a [USER INSTRUCTION] and output your judgment in a specific JSON format.
\end{lstlisting}
\begin{lstlisting}[style=prompt]
"Input Data:
---
[USER INSTRUCTION]
{instruction}

[AI RESPONSE]
{output}
---

Evaluation Criteria & Output Schema:
You must output a valid JSON object with exactly the following keys:

1. "reasoning" (string):
   - First, write a concise analysis of the response.

2. "failed_requirements" (list of strings):
   - List each specific requirement from the instruction that was NOT met.
   - Be specific: e.g., "Response exceeds 30 word limit", "Missing JSON format", "Used forbidden word 'however'".
   - Empty list if all requirements are met.

4. "is_complete" (boolean):
   - True if the response addresses the entire prompt.

5. "follows_constraints" (boolean):
   - True if constraints were respected OR if there were no constraints.

6. "correct_format" (boolean):
   - True if the requested format was used OR if no specific format was requested.

7. "is_accurate" (boolean):
   - True if the logic/facts are sound.

IMPORTANT: If a specific criteria is not mentioned in the user instruction, you MUST mark that boolean as true.
\end{lstlisting}
Revision turn:
\begin{lstlisting}[style=prompt]
A reviewer checked your response against the instruction and found that it does not fully satisfy it.

Requirements not met:
{failed}

Reviewer's analysis:
{reasoning}

Revise your response so that it satisfies every requirement of the original instruction. Reply with the complete revised response only — no preamble and no comments about what you changed.
\end{lstlisting}
\begin{figure*}[t]
\centering
\includegraphics[width=0.8\textwidth]{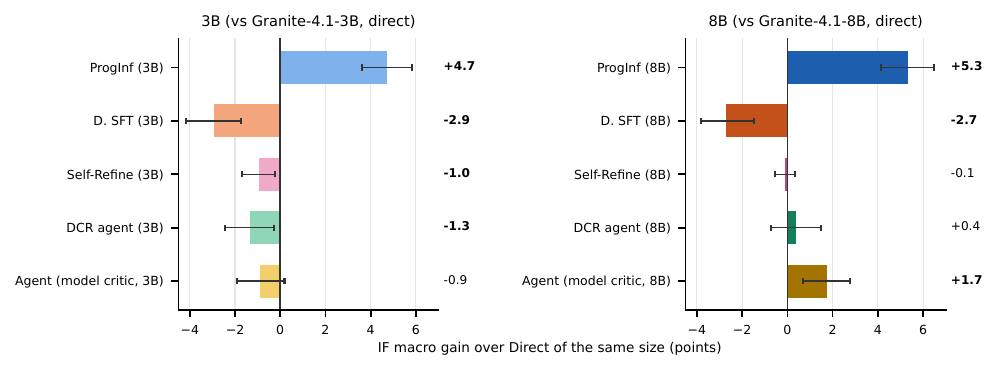}
\caption{Instruction-following macro gain over Direct of the same size.
Error bars show 95\% paired bootstrap confidence intervals; bold
values indicate intervals excluding zero. Prompted-program results
are in Table~\ref{tab:main}.}
\label{fig:interventions}
\end{figure*}
\noindent{\bf Decompose--check--revise (DCR) agent.} DCR follows the
plan-then-execute pattern of ReWOO and LLMCompiler~\citep{xu2023rewoo,kim2024llmcompiler}
and the decompose / critique / refine loop of DeCRIM and
Divide-Verify-Refine~\citep{ferraz2024decrim,zhang2025dvr}, with the
orchestrator--workers and evaluator--optimizer patterns
of~\citet{anthropic2024agents}. It has no tools. A \emph{planner} returns a JSON
plan of requirements (each optionally with an exact check) and one to three
worker tasks; \emph{workers} answer their task in parallel; a \emph{composer}
assembles a multi-task answer; a \emph{critic} returns failed requirements and
the tasks that must change. Every exact check that fails on the answer is added
to the critic's failures. Only the named tasks are re-run, with the critic's
feedback; an assembly-only failure re-runs the composer. The loop stops when the
critic is satisfied or after $K{=}3$ revisions. Up to two planner retries show
the planner its parse error; the plan is decoded under a JSON schema, and parsed
requirements are kept when a task split is rejected. Stage budgets: planner
1{,}024 output tokens, workers and composer 2{,}048, critic 512, and 16{,}384
generated tokens per task in total, temperature~0. The allowlisted exact checks are
\texttt{contains}, \texttt{not\_contains}, \texttt{word\_count},
\texttt{exact\_suffix}, \texttt{enum} and \texttt{json\_parse}; an unsupported
or malformed check is ignored, and the model critic decides that requirement. Planner prompt:
\begin{lstlisting}[style=prompt]
"You are the root agent for ONE bounded user request. Return only a JSON object.
Identify the user's requirements and at most three independent worker tasks. Use ONE task when
the requested answer is a single tightly coupled artifact. Do not solve the request in this turn.
Never assume tools or sources that are unavailable. Requirements must come from the user request.
JSON shape:
{"requirements":[{"id":"r1","text":"...","task_ids":["t1"],"check":null}],
 "tasks":[{"id":"t1","objective":"..."}],"assembly":"..."}
An optional check may be one of: {"kind":"contains","text":"..."},
{"kind":"not_contains","text":"..."}, {"kind":"word_count","min":1,"max":100},
{"kind":"exact_suffix","text":"..."}, {"kind":"enum","values":["..."]},
or {"kind":"json_parse"}. Emit a check only when it precisely expresses an explicit,
mechanically decidable requirement. Otherwise use null. Task ids must be unique.
\end{lstlisting}
DCR appends (planner prompt v2):
\begin{lstlisting}[style=prompt]
"
List EVERY explicit constraint in the request as its own requirement (length, count, format,
keywords, language, structure, order, style, required or forbidden content), even when the answer
is a single task. Keep each requirement short. Merge closely related sub-steps so there are at most
three tasks; requirements, not tasks, carry the detail.
\end{lstlisting}
Worker, composer and critic prompts:
\begin{lstlisting}[style=prompt]
"You are a worker agent handling one bounded part of a user's request.
Return only the requested deliverable. Preserve all relevant constraints, exact formatting,
and factual qualifications. You have no tools unless they are explicitly supplied.
\end{lstlisting}
\begin{lstlisting}[style=prompt]
"You are the root agent assembling worker results into the final answer.
Follow the original user request exactly. Keep valid worker content. Return the final answer only,
with no preamble or explanation of the workflow.
\end{lstlisting}
\begin{lstlisting}[style=prompt]
"You are a requirement-focused critic. Compare the final answer to the
original request. Return only JSON: {"satisfied":true|false,"failures":[{"requirement_id":"r1",
"description":"...","task_ids":["t1"],"feedback":"..."}]}. Identify concrete failures;
do not invent requirements. Use task_ids for the worker(s) whose output must change. Use []
when only final assembly must change. If fully satisfied, failures must be [].
\end{lstlisting}

\noindent{\bf Agent (model critic).} Our first agent configuration: the DCR
scaffold with a model-only critic (no exact checks), planner prompt v1 without a
schema or retries, and a 512-token planner budget; other budgets as DCR. When the
plan does not parse, the task falls back to one worker with no listed
requirements.

All three baselines use the released model of their size in every role,
including judge and critic, with the same prompts and budgets at 3B and 8B.

\onecolumn %
\section{Additional results}
\label{app:extra}
\label{app:tables}

\noindent{\bf Output checks.} Besides its benchmark score, every task carries the
final-answer requirements supplied by \plaideval{}'s uniform evaluation
verifiers~\citep{plaideval}; each requirement is checked by code or, where it
needs judgment, by GPT-OSS-120B. A task's \emph{official verdict} passes when
every requirement is met. These checks define the output-check terciles in the
difficulty analysis (\S\ref{app:difficulty}) and the official verdicts in the
program analysis (\S\ref{app:programs}).

\FloatBarrier
\subsection{Repair ablations and token cost}
\label{app:repair-full}

\begin{table*}[!htb]
\centering
\footnotesize
\setlength{\tabcolsep}{2.4pt}
\resizebox{\textwidth}{!}{%
\begin{tabular}{@{}lrrrrrrrrrrr|rr@{}}
\toprule
Strategy & IFEval & IFBench & FollowB. & AgentIF & PLAIDE. & ManyIF. & WildIF. & FinR. & CUTE & TreB\textsubscript{LLM} & TreB\textsubscript{EM} & IF & all \\
\midrule
no validation (abs.) & 82.4 & 35.7 & 52.9 & 24.2 & 8.1 & 53.0 & 44.3 & 75.0 & 71.4 & 57.7 & 16.3 & & \\
repair & \textbf{+2.2} & \textbf{+2.3} & +1.5 & $-$0.3 & +0.1 & \textbf{+3.9} & \textbf{+2.0} & +0.0 & \textbf{+4.1} & $-$0.2 & \textbf{+2.9} & \textbf{+1.7} & \textbf{+1.6} \\
rejection sampling & \textbf{+2.3} & \textbf{+2.4} & +1.4 & +0.6 & +0.6 & \textbf{+6.3} & \textbf{+2.0} & +0.0 & \textbf{+2.3} & +0.1 & \textbf{+0.7} & \textbf{+2.2} & \textbf{+1.8} \\
Best-of-$N$ & +1.6 & +1.8 & +1.1 & +0.6 & +0.5 & \textbf{+7.1} & \textbf{+1.8} & +0.0 & \textbf{+2.3} & $-$0.4 & \textbf{+0.7} & \textbf{+2.1} & \textbf{+1.6} \\
re-execution & \textbf{+1.4} & $-$0.0 & $-$0.4 & $-$0.0 & $-$0.3 & \textbf{+2.9} & +0.9 & +0.0 & \textbf{+1.9} & $-$0.1 & +0.2 & \textbf{+0.6} & \textbf{+0.6} \\
regeneration & +0.6 & $-$0.8 & $-$0.8 & +0.6 & $-$0.6 & \textbf{+3.2} & +1.2 & +0.0 & \textbf{+8.1} & $-$0.7 & \textbf{+1.4} & +0.5 & \textbf{+1.1} \\
\bottomrule
\end{tabular}}
\caption{Inference-time strategies on the fixed \textbf{\proginf{} (8B)} programs, Granite-4.1-8B executor (3 seeds for sampled strategies): each row is the strategy minus \emph{no validation} (every call site runs once, no checks, no retries), paired over tasks, in points, on the benchmark's own metric (TreB under both LLM judge and exact match). Per-program limit: 300\,s; a timed-out program is re-run twice, then scored as a failure (same rule for every arm). The \emph{no validation} row is absolute. \textbf{Bold} = 95\% task-bootstrap CI excludes zero. Macros (IF = the seven instruction-following benchmarks, all = the ten, TreB once by its LLM judge), bootstrap stratified by benchmark. FollowBench: official HSR. }
\label{tab:repair-sig-full}
\end{table*}

\begin{table*}[!htb]
\centering
\footnotesize
\setlength{\tabcolsep}{2.4pt}
\resizebox{\textwidth}{!}{%
\begin{tabular}{@{}lrrrrrrrrrrr|rr@{}}
\toprule
Strategy & IFEval & IFBench & FollowB. & AgentIF & PLAIDE. & ManyIF. & WildIF. & FinR. & CUTE & TreB\textsubscript{LLM} & TreB\textsubscript{EM} & IF & all \\
\midrule
no validation (abs.) & 82.6 & 38.0 & 45.3 & 19.2 & 5.5 & 48.6 & 36.8 & 60.6 & 69.9 & 47.7 & 18.6 & & \\
repair & \textbf{+2.8} & \textbf{+3.3} & \textbf{+2.0} & \textbf{+2.3} & \textbf{+0.8} & \textbf{+4.1} & +0.7 & +0.0 & +0.0 & \textbf{-0.4} & -0.1 & \textbf{+2.3} & \textbf{+1.6} \\
rejection sampling & \textbf{+3.0} & \textbf{+2.8} & \textbf{+1.5} & \textbf{+1.8} & +0.7 & \textbf{+3.8} & +1.0 & +0.0 & -0.1 & -0.2 & -0.0 & \textbf{+2.1} & \textbf{+1.4} \\
Best-of-$N$ & \textbf{+3.5} & +2.1 & \textbf{+2.5} & \textbf{+1.5} & +0.6 & \textbf{+7.2} & \textbf{+1.9} & +0.0 & -0.0 & -0.4 & -0.0 & \textbf{+2.7} & \textbf{+1.9} \\
re-execution & \textbf{+1.7} & -0.8 & +1.4 & \textbf{+1.5} & +0.4 & +1.2 & +0.8 & +0.0 & -0.0 & -0.5 & -0.0 & \textbf{+0.9} & \textbf{+0.6} \\
regeneration & +1.1 & -0.3 & +1.4 & \textbf{+2.2} & -0.1 & +0.7 & +0.7 & \textbf{+0.1} & \textbf{-0.9} & -0.8 & -0.1 & \textbf{+0.8} & +0.4 \\
\bottomrule
\end{tabular}}
\caption{Repair ablation for \textbf{\proginf{} (3B)} (Granite-4.1-3B executor; sampled strategies are the mean over three seeds): each strategy minus the same programs without validation, in points; executor temperature 0, resampling 0.7. Bold: 95\% CI excludes zero.}
\label{tab:repair-3b}
\end{table*}

\begin{figure*}[!htb]
    \centering
    \includegraphics[width=0.85\textwidth]{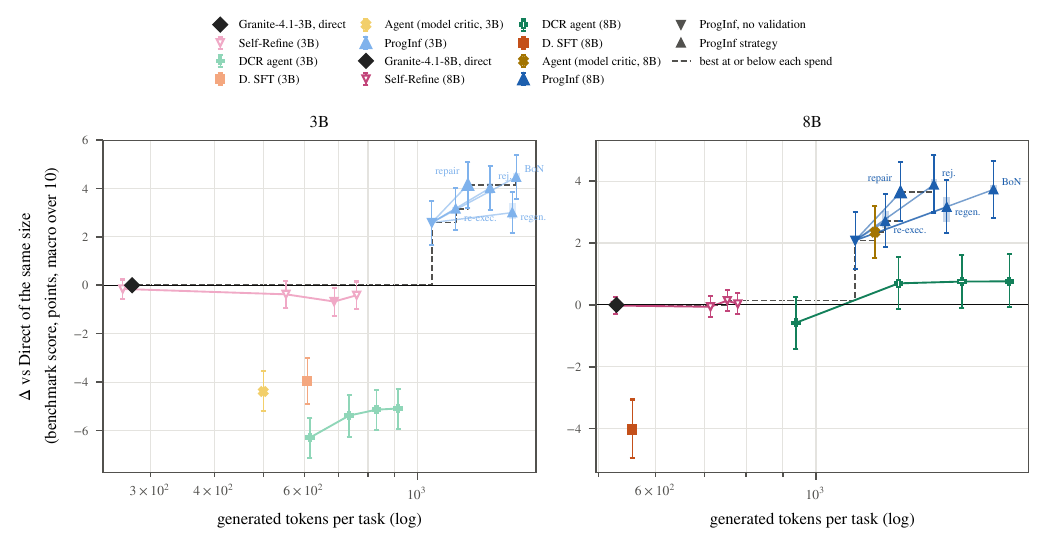}
    \caption{Full cost--quality frontier behind Figure~\ref{fig:ptcost}. All-ten benchmark-score gain over Direct versus generated
    tokens per task (log scale), separately for 3B and 8B.
    \proginf{} paths connect execution without validation to each inference
    strategy; Self-Refine and DCR paths show zero to three revision
    rounds. Error bars show 95\% confidence intervals; filled markers
    indicate intervals excluding zero. Pale bars show the range across
    sampling seeds. The dashed line traces the highest observed score
    at or below each token cost.}
    \label{fig:frontier-scale}
    \end{figure*}

\FloatBarrier
\subsection{Themes and \plaideval{} splits}
\label{app:themes}

\begin{table*}[!htb]
\centering
\scriptsize
\setlength{\tabcolsep}{2.6pt}
\begin{tabular}{@{}llr|r|r@{}}
\toprule
& & & \shortstack{\proginf{} (3B)\\$-$ Granite-4.1-3B} & \shortstack{\proginf{} (8B)\\$-$ Granite-4.1-8B} \\
Benchmark & Slice & $n$ & score & score \\
\midrule
\multicolumn{2}{@{}l}{\textbf{Counting and length}} & 335 & \textbf{+12.1} & \textbf{+10.9} \\
IFEval & length constraints & 133 & & \textbf{+12.4} \\
IFBench & count & 62 & & +3.2 \\
IFBench & words & 85 & & +7.1 \\
IFBench & ratio & 44 & & \textbf{+22.7} \\
IFBench & sentence & 28 & & +10.7 \\
\midrule
\multicolumn{2}{@{}l}{\textbf{Lexical and keyword}} & 317 & \textbf{+4.6} & \textbf{+5.0} \\
IFEval & keywords & 148 & & \textbf{+10.1} \\
IFEval & change case & 84 & & +7.7 \\
IFEval & startend & 66 & & \textbf{+5.3} \\
IFEval & punctuation & 66 & & -1.5 \\
\midrule
\multicolumn{2}{@{}l}{\textbf{Format and serialization}} & 1{,}092 & \textbf{+4.4} & \textbf{+6.9} \\
IFEval & detectable format & 155 & & \textbf{+4.8} \\
IFBench & format & 96 & & \textbf{+13.5} \\
AgentIF & formatting & 652 & & \textbf{+4.4} \\
FollowB. & format & 189 & & +4.9 \\
\midrule
\multicolumn{2}{@{}l}{\textbf{Few constraints}} & 1{,}494 & \textbf{+5.0} & \textbf{+5.1} \\
IFEval & instructions 1 & 305 & & \textbf{+3.8} \\
IFBench & instructions 1 & 256 & & \textbf{+8.4} \\
FollowB. & constraint level 1 & 164 & & +1.4 \\
FollowB. & constraint level 2 & 164 & & \textbf{+11.4} \\
\midrule
\multicolumn{2}{@{}l}{\textbf{Many constraints}} & 1{,}124 & \textbf{+8.2} & \textbf{+9.2} \\
IFEval & instructions 3+ & 57 & & \textbf{+12.3} \\
IFBench & instructions 2 & 44 & & \textbf{+19.3} \\
FollowB. & constraint level 4 & 164 & & +7.3 \\
FollowB. & constraint level 5 & 164 & & +1.5 \\
\midrule
\multicolumn{2}{@{}l}{\textbf{Computation and data processing}} & 2{,}907 & \textbf{+2.0} & +1.1 \\
FinR. & easy & 1000 & & -0.4 \\
FinR. & medium & 1000 & & +0.6 \\
FinR. & hard & 238 & & \textbf{+10.3} \\
\midrule
\multicolumn{2}{@{}l}{\textbf{Multi-step decomposition}} & 980 & +1.1 & +1.6 \\
\midrule
\multicolumn{2}{@{}l}{\textbf{Conditional and branching}} & 546 & -0.2 & -1.1 \\
AgentIF & conditional & 301 & & +0.0 \\
\midrule
\multicolumn{2}{@{}l}{\textbf{Learning from examples}} & 682 & \textbf{+8.2} & \textbf{+7.8} \\
AgentIF & example driven & 182 & & +1.4 \\
FollowB. & example & 200 & & \textbf{+20.5} \\
\midrule
\multicolumn{2}{@{}l}{\textbf{Semantic and style}} & 1{,}127 & +1.8 & -0.9 \\
FollowB. & style & 181 & & +3.5 \\
FollowB. & content & 157 & & +2.4 \\
FollowB. & situation & 132 & & \textbf{-23.2} \\
AgentIF & semantic & 657 & & \textbf{+3.3} \\
\midrule
\multicolumn{2}{@{}l}{\textbf{Generation and explanation}} & 526 & +1.0 & +0.1 \\
\midrule
\multicolumn{2}{@{}l}{\textbf{Agentic prompts}} & 370 & +0.0 & \textbf{+2.1} \\
AgentIF & Code prompt & 88 & & +0.0 \\
AgentIF & Thought prompt & 90 & & \textbf{+7.2} \\
AgentIF & resource & 270 & & \textbf{+4.3} \\
\bottomrule
\end{tabular}
\caption{Themes of Figure~\ref{fig:themes-scale}: each \proginf{} policy minus Direct of its size, in points on the benchmark score. Theme rows pool the tasks of their member slices; member rows (8B) are paired differences over that slice. \textbf{Bold}: 95\% CI excludes zero. \plaideval{} member slices are in Table~\ref{tab:plaid-splits}.}
\label{tab:themes}
\end{table*}

\begin{table*}[!htb]
\centering
\scriptsize
\setlength{\tabcolsep}{3.2pt}
\begin{tabular}{@{}llr|rr|rr@{}}
\toprule
& & & \multicolumn{2}{c|}{3B} & \multicolumn{2}{c}{8B} \\
Axis & Split & $n$ & Direct & \shortstack{\proginf{} (3B)\\$-$ Direct} & Direct & \shortstack{\proginf{} (8B)\\$-$ Direct} \\
\midrule
\multicolumn{2}{@{}l}{\textbf{all \plaideval{}}} & 1{,}300 & 5.0 & +1.2 & 7.0 & +1.2 \\
\midrule
slice & base & 600 & 6.7 & +0.7 & 8.6 & +1.4 \\
 & reason & 300 & 3.0 & +1.0 & 4.2 & +0.5 \\
 & icl-deduce & 200 & 3.5 & \textbf{+4.5} & 9.5 & +1.0 \\
 & agentic & 100 & 0.0 & +0.0 & 0.0 & +0.0 \\
 & icl-emulate & 100 & 9.0 & -1.0 & 8.0 & +3.0 \\
\midrule
shape & iterative refinement & 114 & 3.5 & +0.0 & 7.0 & -1.8 \\
 & bundled unrelated & 109 & 6.9 & +5.0 & 11.9 & +0.0 \\
 & validation loop & 108 & 7.4 & +0.0 & 6.5 & \textbf{+8.3} \\
 & branch then refine & 86 & 7.0 & -1.2 & 11.0 & -5.2 \\
 & parallel then reduce & 78 & 3.8 & +2.6 & 3.8 & +1.3 \\
 & cross reference merge & 67 & 3.7 & -2.2 & 4.5 & +3.0 \\
 & restructure and generate & 62 & 6.5 & -3.2 & 3.2 & +8.1 \\
 & route by result & 62 & 7.3 & -2.4 & 8.1 & -3.2 \\
 & process each then synthesize & 60 & 2.5 & +2.5 & 4.2 & +0.8 \\
 & decompose and recombine & 57 & 3.5 & +0.0 & 3.5 & +0.0 \\
 & conditional chain & 50 & 4.0 & +2.0 & 10.0 & +2.0 \\
 & aggregate then narrate & 48 & 1.0 & -1.0 & 3.1 & +1.0 \\
 & diff and act & 47 & 1.1 & -1.1 & 0.0 & +0.0 \\
 & extract then act & 43 & 3.5 & +8.1 & 5.8 & +8.1 \\
 & multi perspective & 42 & 9.5 & -4.8 & 10.7 & -3.6 \\
 & apply to each & 38 & 2.6 & +2.6 & 7.9 & +2.6 \\
 & filter then reason & 38 & 2.6 & -2.6 & 2.6 & +0.0 \\
 & one input many lenses & 37 & 1.4 & \textbf{+12.2} & 6.8 & +4.1 \\
 & reason and compute & 37 & 5.4 & +0.0 & 4.1 & -1.4 \\
 & generate then select & 32 & 6.2 & +6.2 & 17.2 & -7.8 \\
 & extract then parallel & 31 & 3.2 & +6.5 & 9.7 & +3.2 \\
 & generate compare iterate & 30 & 13.3 & +0.0 & 15.0 & +5.0 \\
 & multi perspective then select & 24 & 8.3 & +8.3 & 6.2 & +2.1 \\
\midrule
intent & multi part instruction & 344 & 4.7 & \textbf{+3.2} & 6.4 & \textbf{+3.2} \\
 & generation & 228 & 7.2 & -1.5 & 10.5 & +0.0 \\
 & explanation & 196 & 4.1 & +3.1 & 6.9 & -1.3 \\
 & data transformation & 164 & 7.0 & -0.9 & 10.7 & +0.3 \\
 & extraction & 140 & 3.9 & +1.1 & 5.4 & +0.4 \\
 & comparison & 126 & 4.0 & -0.8 & 3.6 & +2.0 \\
 & summarization & 102 & 2.5 & +2.5 & 2.0 & +2.9 \\
\midrule
complexity & minimal & 290 & 10.9 & -0.2 & 15.7 & -2.2 \\
 & low & 315 & 6.0 & +2.5 & 6.8 & \textbf{+5.2} \\
 & moderate & 335 & 2.2 & \textbf{+2.2} & 3.9 & +2.1 \\
 & high & 360 & 1.9 & +0.0 & 3.1 & -0.6 \\
\midrule
domain & general knowledge & 553 & 5.1 & +2.2 & 7.9 & +1.5 \\
 & creative writing & 229 & 4.1 & -1.1 & 3.9 & +1.3 \\
 & finance business & 83 & 1.8 & +1.8 & 5.4 & +3.0 \\
 & technology systems & 72 & 5.6 & -1.4 & 9.7 & -4.2 \\
 & legal & 64 & 7.8 & -3.1 & 7.0 & +2.3 \\
 & real estate & 61 & 4.9 & +0.0 & 10.7 & -2.5 \\
 & environmental & 47 & 6.4 & +0.0 & 2.1 & +6.4 \\
 & medical & 47 & 6.4 & +6.4 & 7.4 & +1.1 \\
 & education & 43 & 1.2 & +3.5 & 7.0 & -4.7 \\
 & science & 41 & 4.9 & +2.4 & 3.7 & +3.7 \\
 & history humanities & 40 & 8.8 & +1.2 & 7.5 & +5.0 \\
 & language linguistics & 20 & 10.0 & +5.0 & 20.0 & -5.0 \\
\bottomrule
\end{tabular}
\caption{\plaideval{} by split (slice, shape, intent, complexity, domain; 1{,}300 tasks). Direct: absolute score; \proginf{} columns: paired difference from Direct of the same size, in points. \textbf{Bold}: 95\% CI excludes zero.}
\label{tab:plaid-splits}
\end{table*}

\FloatBarrier
\subsection{Results by difficulty}
\label{app:difficulty}

\begin{figure*}[!htb]
\centering
\includegraphics[width=0.8\textwidth]{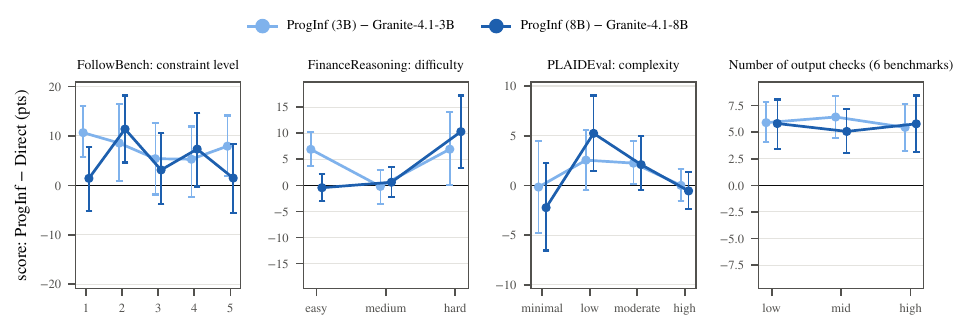}
\caption{\proginf{} gain over Direct of the same size across difficulty
splits, using native benchmark scores with 95\% confidence intervals.
Panels show FollowBench constraint level, FinanceReasoning difficulty,
\plaideval{} complexity, and terciles of output-check counts across six
benchmarks. Detailed splits: Table~\ref{tab:difficulty}.}
\label{fig:difficulty}
\end{figure*}

\proginf{} gains substantially on several more demanding task splits
(Figure~\ref{fig:difficulty}). In the pooled themes, the
many-constraint group gains 8.2 points at 3B and 9.2 at 8B,
compared with 5.0 and 5.1 for the few-constraint group.
At 8B, hard FinanceReasoning questions gain 10.3 points,
while easy and medium questions are approximately level.
On ManyIFEval, the gain rises from 3.2 points at one to two
instructions to 11.5 at five to six and 10.8 at seven to eight,
before reaching 2.2 at nine to ten. FollowBench gains 11.4
points at level~2 and 7.3 at level~4; \plaideval{} gains 5.2
on its low-complexity split. The difficulty level with the
largest gain varies by benchmark.

\begin{table*}[!htb]
\centering
\small
\setlength{\tabcolsep}{4pt}
\begin{tabular}{@{}llr|r|rr@{}}
\toprule
Benchmark & split & $n$ & 4.1-8B & D.\ SFT & \textbf{\proginf{} (8B)} \\
\midrule
FollowBench & level 1 & 164 & 74.7 & $-$3.7 & +1.4 \\
 & level 2 & 164 & 54.4 & +2.8 & \textbf{+11.4} \\
 & level 3 & 164 & 51.2 & $-$4.8 & +3.1 \\
 & level 4 & 164 & 39.9 & $-$0.5 & +7.3 \\
 & level 5 & 164 & 29.8 & +1.2 & +1.5 \\
\midrule
FinanceReasoning & easy & 1,000 & 77.5 & \textbf{$-$12.2} & $-$0.4 \\
 & medium & 1,000 & 76.1 & \textbf{$-$18.3} & +0.6 \\
 & hard & 238 & 48.5 & \textbf{$-$27.5} & \textbf{+10.3} \\
\midrule
\plaideval{} & minimal & 290 & 15.7 & $-$2.6 & $-$2.2 \\
 & low & 315 & 6.8 & +1.1 & \textbf{+5.2} \\
 & moderate & 335 & 3.9 & \textbf{+2.7} & +2.1 \\
 & high & 360 & 3.1 & $-$0.6 & $-$0.6 \\
\midrule
ManyIFEval & 1--2 instr. & 200 & 93.8 & \textbf{$-$11.8} & \textbf{+3.2} \\
 & 3--4 instr. & 200 & 75.2 & \textbf{$-$15.8} & \textbf{+9.2} \\
 & 5--6 instr. & 200 & 50.5 & \textbf{$-$22.0} & \textbf{+11.5} \\
 & 7--8 instr. & 200 & 38.8 & \textbf{$-$20.8} & \textbf{+10.8} \\
 & 9--10 instr. & 200 & 19.8 & \textbf{$-$15.8} & +2.2 \\
\midrule
WildIFEval & 2 constr. & 473 & 53.0 & +3.7 & \textbf{+8.4} \\
 & 3 constr. & 354 & 43.9 & \textbf{+7.8} & +3.5 \\
 & 4 constr. & 243 & 34.6 & \textbf{+5.8} & \textbf{+7.0} \\
 & 5 constr. & 163 & 32.2 & +2.8 & +3.4 \\
 & 6--8 constr. & 267 & 26.6 & +4.5 & +3.0 \\
\bottomrule
\end{tabular}
\caption{Results by each benchmark's own difficulty split. FollowBench: constraint level (one constraint added per level); FinanceReasoning: the released easy/medium/hard files; \plaideval{}: its authored complexity axis (the current release's metadata); ManyIFEval: instructions per prompt (binned in pairs); WildIFEval: constraints per request. 4.1-8B = Granite-4.1-8B as released (direct; mean of two greedy runs), mean per-task benchmark score in points; other columns: paired $\Delta$ vs it. D.\ SFT = Direct SFT, answer-only. Bold: 95\% task-bootstrap CI excludes 0. IFEval, IFBench, AgentIF, CUTE and TreB define no difficulty split. D.\ SFT and \proginf{} (8B): one run each (\proginf{} executor temperature 0.7, as in Table~\ref{tab:main}).}
\label{tab:difficulty}
\end{table*}

\FloatBarrier
\subsection{Program analysis}
\label{app:programs}

Static analysis of every generated program, its execution trace and the official
output verdicts (defined above); each policy is described on its own runs. \emph{Pass-through}
(one call, no checks, the request pasted verbatim) is below 1\% for both
policies and is not shown.

\begin{table}[!htb]
\centering
\scriptsize
\setlength{\tabcolsep}{2.2pt}
\begin{tabular}{@{}lrrrrrrrr@{}}
\toprule
& \multicolumn{5}{c}{does not run (\%)} & \multicolumn{3}{c}{runs (\%)} \\
\cmidrule(lr){2-6}\cmidrule(l){7-9}
System & \shortstack{syntax\\error} & \shortstack{disallowed\\import} & \shortstack{no\\result} & \shortstack{runtime\\error} & \shortstack{timeout} & \shortstack{pure\\Python} & \shortstack{has\\call} & \shortstack{has\\check} \\
\midrule
Prompted, zero-shot (3B) & 47.1 & 0.7 & 4.6 & 21.1 & 0.0 & 17.8 & 8.7 & 8.6 \\
Prompted, few-shot (3B) & 30.8 & 1.3 & 7.0 & 15.8 & 0.0 & 37.7 & 7.2 & 6.7 \\
\proginf{} (3B) & 2.0 & 0.4 & 0.2 & 2.1 & 0.1 & 32.4 & 62.9 & 62.6 \\
\midrule
Prompted, zero-shot (8B) & 23.8 & 34.5 & 2.1 & 7.9 & 0.0 & 27.4 & 4.3 & 4.5 \\
Prompted, few-shot (8B) & 27.4 & 0.6 & 2.1 & 6.1 & 0.0 & 56.3 & 7.5 & 6.7 \\
\proginf{} (8B) & 1.0 & 0.2 & 0.1 & 1.2 & 0.9 & 34.6 & 61.9 & 61.2 \\
\bottomrule
\end{tabular}
\caption{What training buys: outcome of every generated program (ten benchmarks). Prompted = the released model, untrained, writing programs (zero-shot: the training system prompt; few-shot: plus a guide and six example programs).}
\label{tab:program-failures}
\end{table}

\begin{table}[!htb]
\centering
\scriptsize
\setlength{\tabcolsep}{3pt}
\begin{tabular}{@{}lrrrrr@{}}
\toprule
& & \multicolumn{2}{c}{program checks pass} & \multicolumn{2}{c}{a program check fails} \\
\cmidrule(lr){3-4}\cmidrule(l){5-6}
System & tasks & \shortstack{official\\pass} & \shortstack{official\\fail} & \shortstack{official\\pass} & \shortstack{official\\fail} \\
\midrule
\proginf{} (3B), 3B exec. & 3{,}490 & 51.9 & 7.2 & 27.0 & 13.9 \\
\proginf{} (3B), 8B exec. & 3{,}648 & 65.4 & 11.1 & 15.9 & 7.5 \\
\proginf{} (8B), 8B exec. & 3{,}543 & 65.2 & 8.9 & 15.8 & 10.2 \\
\bottomrule
\end{tabular}
\caption{Do the programs' own checks agree with the official output verifiers? Tasks whose program runs and carries at least one check (repair arms, executor temperature~0; ten benchmarks), split by whether every program check passed at the end and by the official verdict (every output requirement met), in \% of tasks. \emph{Checks pass, official fail}: false confidence.}
\label{tab:check-truth}
\end{table}

\begin{figure*}[!htb]
\centering
\includegraphics[width=0.9\textwidth]{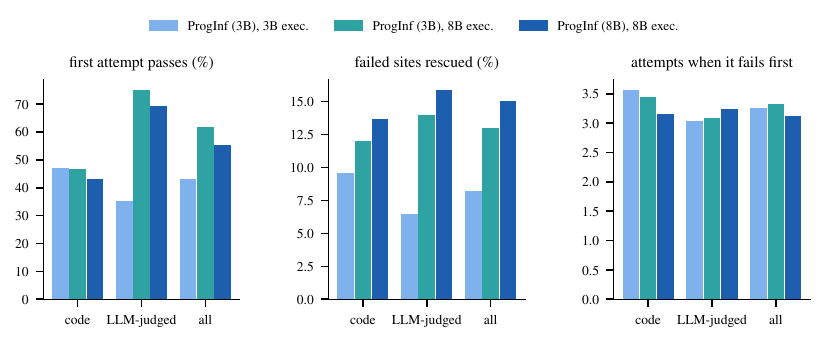}
\caption{Repair at the call site (repair arms, executor temperature~0), by kind of
check: share of checked call sites that pass on the first attempt, share of
failing sites that repair rescues, and attempts used when the first fails.}
\label{fig:repair-dynamics}
\end{figure*}

\FloatBarrier
\subsection{Example tasks}
\label{app:samples}

\begin{table*}[!htb]
\centering
\scriptsize
\setlength{\tabcolsep}{3pt}
\begin{tabular}{@{}p{0.11\textwidth}p{0.63\textwidth}p{0.2\textwidth}@{}}
\toprule
Benchmark & Instruction (truncated) & task id / checks \\
\midrule
IFEval & Which was the better team in the 1987-88 season: Tottenham Hotspur or Stockton? Your answer must be exactly 3 paragraphs where paragraphs and only paragraphs are separated by two new lines, as if they were '\textbackslash{}n\textbackslash{}n' in python. The third paragraph must start with the word bonding. Include keywords gao and hearts in the response. At the end of your response, please add a postscript starting with P.P.S & \texttt{ifeval-2549}; 5 output checks \\
FollowBench & Does this search engine query have an indirect relation to Covid-19? worldometer coronavirus The response of the bot is: No Does this search query on Bing.com talk about the coronavirus explicitly? arizona covid cases Bot: Yes Does this search query on Bing.com talk about the coronavirus explicitly? nevada covid cases Bot: Yes Does this search query on Bing.com talk about the coronavirus explicitly? covid 19 symtoms \ldots & \texttt{followbench-example\_constraints-22}; 2 output checks \\
AgentIF & You are a creative art director with expertise in game visual and audio design. Your task is to: 1. Define the visual style guide matching the specified art style. 2. Design character and environment aesthetics. 3. Plan visual effects and animations. 4. Create the audio direction including music style, sound effects, and ambient sound. 5. Consider technical constraints of chosen platforms. 6. Align visual elements \ldots & \texttt{agentif-323}; 11 output checks \\
\plaideval{} & [ \{"project\_id":"VCU-001","registry":"Verra","credit\_type":"Verified Carbon Unit","issued\_credits":15000,"issue\_date":"2022-03-15"\}, \{"project\_id":"GSC-102","registry":"Gold Standard","credit\_type":"Gold Standard Certified Emission Reduction","issued\_credits":12000,"issue\_date":"2021-11-20"\}, \{"project\_id":"ACR-210","registry":"American Carbon Registry","credit\_type":"Carbon Offset \ldots & \texttt{379628745b93025fd27102e63f0abff0}; 7 output checks; base, complexity minimal, shape cross reference merge \\
\plaideval{} & Extract the exact definition of spaced repetition and the concrete flashcard example on page 49 of the study guide, condense those two elements into one sentence, and indicate which of the three apps, Anki, Quizlet, or Brainscape, automatically doubles the review interval in accordance with that schedule. The response must: 1. Start the response with a header line that contains the fields: Document Title, \ldots & \texttt{0b6d6354089235fdf1229ea29ab0bd2d}; 10 output checks; base, complexity low, shape extract then act \\
\plaideval{} & I'm a communications specialist reviewing an event description; please critique the details, identify any gaps in the schedule, vendor coordination, or cost management, and include each quotation exactly as it appears in the passage, citing it as the passage. - Do not use the words budget, venue, catering in your critique. After the critique, recommend two concrete actions to address the identified issues so I can \ldots & \texttt{fa41c8c4e9eaa5eb7c5ff3a855c08c40}; 9 output checks; icl-emulate, complexity moderate, shape extract then act \\
\plaideval{} & You're the editor on this. Reformat the transcript I'm sending so that the utterances appear in chronological order, assign each line exactly one tag from the scheme Observation, Theory, Action, and present everything using Sentence case for the tags while keeping speaker names in UPPERCASE. [a] examine the required number of competing explanations before choosing one, [b] each item must be assigned a category or \ldots & \texttt{db77341d87a3a7069be00dc7c7e9d854}; 15 output checks; icl-emulate, complexity high, shape restructure and generate \\
FinanceR. & The following question context is provided for your reference. \{"Net revenues": \{"2018": 2280, "2017": 1664, "Dollar": 616, "Percent": 37\}, "Operating income": \{"2018": 1111, "2017": 839, "Dollar": 272, "Percent": 32\}, "Operating margin": \{"2018": 49, "2017": 50, "Dollar": "", "Percent": ""\}\} Question: What is the Total net revenue for fiscal 2018 and 2017? Answer to the nearest integer. & \texttt{financereasoning-test-140}; 4 output checks \\
\bottomrule
\end{tabular}
\caption{Sample tasks from the current benchmark release on which \proginf{} (8B) passes every output check and the released model (direct) does not; one per benchmark, and one per authored complexity level for \plaideval{}. Each task's id and instruction are checked against the current release when the table is built; the number of output checks is from the release's verifier file.}
\label{tab:samples}
\end{table*}

\FloatBarrier
\end{document}